\pdfoutput=1
\documentclass{article} 
\usepackage{iclr2027_conference,times}

\usepackage{amsmath,amsfonts,bm}

\def\eqref#1{equation~\ref{#1}}

\def\1{\bm{1}}

\DeclareMathAlphabet{\mathsfit}{\encodingdefault}{\sfdefault}{m}{sl}
\SetMathAlphabet{\mathsfit}{bold}{\encodingdefault}{\sfdefault}{bx}{n}

\usepackage[hyperfootnotes=false]{hyperref}
\hypersetup{
  hidelinks,
  pdftitle={EvoMA: Evolving Entity Memory Agent for Consistent Long Video Generation},
  pdfauthor={Yifei Jia, Pengjun Fang, Yazhou Xing, Jingyi Fa, Junhong Ruan, Runtao Liu, Yingqing He, Yaguang Wu, Xiangjun Huang, Qifeng Chen}
}
\usepackage{url}

\usepackage{graphicx}
\usepackage{placeins}
\usepackage{booktabs}
\usepackage{multirow}
\usepackage{array}
\usepackage{tcolorbox}
\newcommand{\rev}[1]{#1}
\newcommand{\revstart}{}
\newcommand{\revstop}{}
\tcbuselibrary{listings,breakable,skins}
\newcommand{\benchname}{EvoVideoBench}
\newcommand{\benchlong}{EvoVideo-Long}
\newcommand{\benchinter}{EvoVideo-Interactive}

\title{EvoMA: Evolving Entity Memory Agent for Consistent Long Video Generation}

\author{\textbf{Yifei Jia$^{*1}$ \quad Pengjun Fang$^{*1}$ \quad Yazhou Xing$^{*\dagger 1}$ \quad Jingyi Fa$^{*2}$} \\
\textbf{Junhong Ruan$^{1}$ \quad Runtao Liu$^{1}$ \quad Yingqing He$^{1}$} \\
\textbf{Yaguang Wu$^{2}$ \quad Xiangjun Huang$^{2}$ \quad Qifeng Chen$^{\dagger 1}$} \\[0.5em]
{\normalfont $^{1}$The Hong Kong University of Science and Technology} \\
{\normalfont $^{2}$MetaX} \\[0.3em]
{\normalfont\small Project page: \url{https://yfbacc.github.io/EvoMA/}}
}

\iclrfinalcopy 
\begin{document}

\maketitle
\vspace{-14pt}
\lhead{Preprint} 

\begingroup
\renewcommand{\thefootnote}{\fnsymbol{footnote}}
\footnotetext[1]{Equal contribution.}
\footnotetext[2]{Corresponding authors.}
\endgroup

\begin{abstract}
Consistent long video generation requires preserving entity identity while tracking evolving states. Existing planning-based methods typically predefine entity-state trajectories and visual references, which can diverge from the actual content of generated clips and continuing user inputs. We introduce EvoMA, an Evolving Entity Memory Agent that treats memory management as an online decision-making process. EvoMA maintains a structured memory that separates persistent identities from evolving states and records state histories for characters, scenes, and objects using textual descriptions and visual references. A vision-language agent updates and queries this memory through an \textsc{observe--think--act--verify} loop, dynamically performing \textsc{add}, \textsc{update}, \textsc{noop}, and \textsc{retrieve} operations based on newly generated clips. Memory changes are verified against visual evidence before being committed, while retrieved entity-state references guide subsequent generation. We further train the memory agent with reinforcement learning to improve both memory updates and state retrieval. Experiments show that EvoMA improves identity consistency and state alignment in long and interactive video generation.
\end{abstract}

\section{Introduction}

Long-form video generation is essential to applications such as filmmaking, advertising, storytelling, and interactive content creation, where coherence must be maintained across multiple shots. Recent advances in video generation models~\citep{brooks2024sora, openai2025sora2, deepmind2025veo3, seedance2026, hacohen2026ltx2, hunyuanvideo2025, wan2025wan} and agentic generation frameworks~\citep{lin2023videodirectorgpt, hu2024storyagent, wu2025automated} have made such workflows increasingly feasible through iterative planning, generation, and revision. 
Yet as generation unfolds, entities may evolve due to both generated content and subsequent user edits (e.g., a character may change clothes, an object may be moved or altered, or a scene may be revised), while their identities and previously established states must remain consistent when they reappear. In this work, we study how to dynamically maintain and retrieve evolving entity states so that each new shot remains consistent with prior generated content and user interactions.

This problem is challenging for several reasons. First, the generated state is only partially specified by the initial instruction or plan, with many details determined during generation; memory must therefore be grounded in the generated content rather than the planned trajectory alone. Second, not every visual variation should be remembered: transient actions, viewpoint changes, occlusions, and generation artifacts must be distinguished from persistent state changes. Third, an entity may need to revisit an earlier state rather than simply continue from its latest appearance, requiring selective retrieval over its state history. Errors in either memory writing or retrieval can then propagate across subsequent shots and accumulate over time.

Existing long-video generation methods~\citep{yang2025longlive, zhang2025storymem, yi2025deep, cai2025mixture} address temporal consistency mainly by propagating historical context through previous frames, latent caches, keyframes, or predefined visual references. More recent agentic approaches~\citep{lin2023videodirectorgpt, hu2024storyagent, wu2025automated, huang2026vimax} further introduce structured storyboards, character banks, and memory modules to coordinate generation across shots. However, these mechanisms largely treat memory as either a fixed plan or a collection of historical observations, rather than an explicit record of how individual entities evolve over time.
These limitations call for explicit decisions about which entity states to preserve and retrieve.

\begin{figure}[t]
\centering
\includegraphics[width=\textwidth]{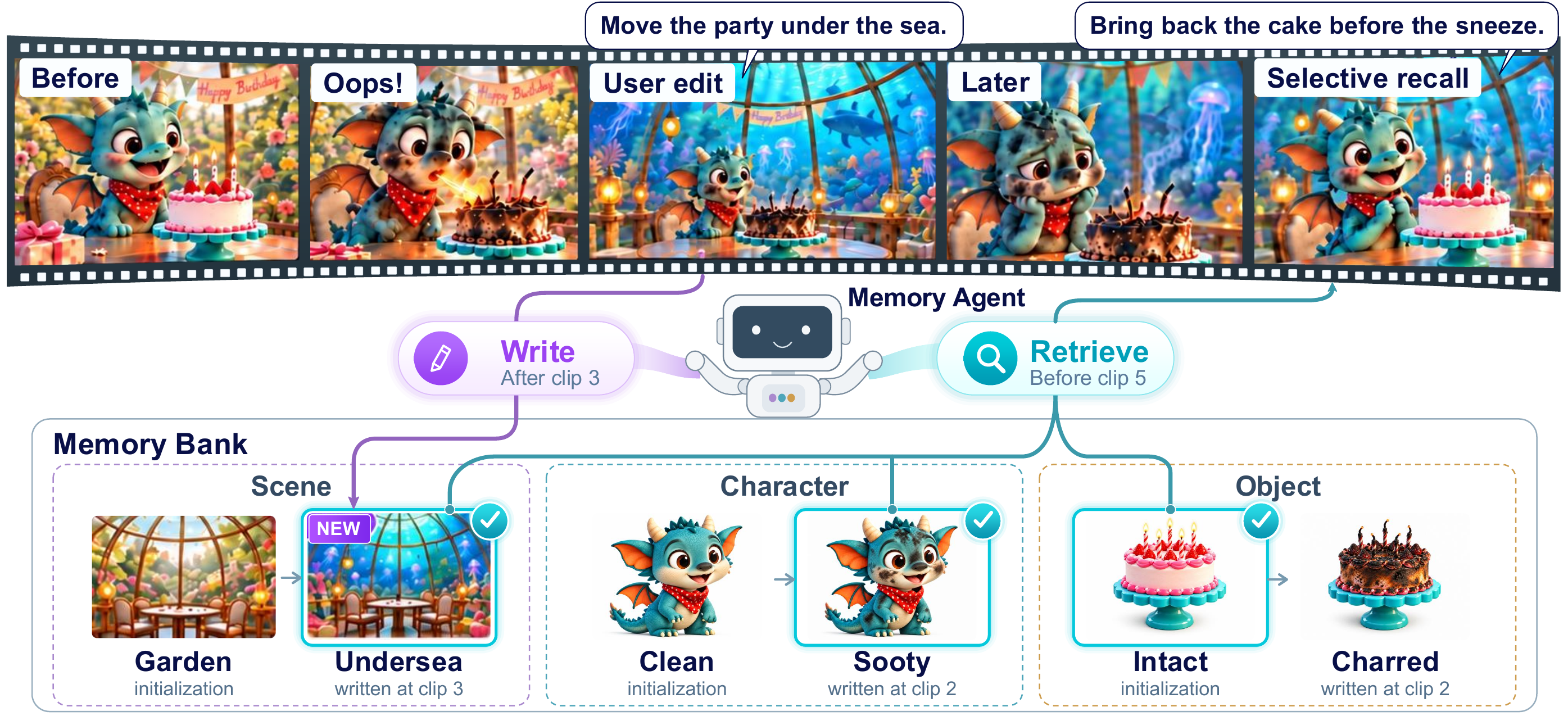}
\caption{\textbf{Dynamic evolving memory in EvoMA.} Compared with a fixed, pre-planned reference bank, EvoMA maintains an \textit{evolving} memory bank whose entity states are dynamically updated during generation (\textsc{Write}), enabling flexible state mutation and selective retrieval of historical states (\textsc{Retrieve}).}
\label{fig:teaser}
\vspace{-5mm}
\end{figure}

In this paper, we formulate long-video memory management as an online decision-making problem over evolving entity states. Our central insight is to separate persistent entity identity from evolving visual states, and to update memory according to generated visual evidence and subsequent user inputs rather than a predefined trajectory. Based on this perspective, we introduce EvoMA, an Evolving Entity Memory Agent that maintains reusable state histories for recurring characters, scenes, and objects (Figure~\ref{fig:teaser}). After each generated clip, a vision-language agent decides whether to \textsc{add}, \textsc{update}, or preserve memory via \textsc{noop}; before the next clip, it \textsc{retrieve}s the entity states most relevant to the current request, enabling earlier states to be revisited when needed.

Reliable memory management further requires distinguishing persistent state changes from transient visual variations and deciding when memory should remain unchanged. EvoMA addresses this with an \textsc{observe--think--act--verify} loop that grounds candidate updates in generated visual evidence and verifies them against existing memory before commitment. \rev{Because effective memory management requires calibrating when to intervene versus preserve memory and evaluating updates by their downstream retrieval utility, we further optimize the writing and retrieval policies via reinforcement learning with structured credit assignment.}

We evaluate EvoMA on long-horizon and interactive multi-shot video generation. Experiments show that dynamically grounded memory improves entity persistence and temporal consistency over static or pre-planned memory, while ablations validate the contributions of grounded verification, policy optimization, and the global planner.

Our main contributions are:
\begin{itemize}
    \item We formulate memory management for long-video generation as an online entity-state decision problem, in which memory is continuously grounded in the realized visual trajectory rather than fixed by a pre-generated plan.
    \item We introduce a dynamic entity-centric memory representation and agentic management loop that separates persistent identities from mutable states and supports explicit \textsc{add}, \textsc{update}, \textsc{noop}, and \textsc{retrieve} operations with visual verification.
    \item We develop reinforcement-learned writing and retrieval policies for deciding when and how memory should evolve and which historical states should condition future generation.
    \item We demonstrate that the resulting system improves consistency in long-horizon and interactive video generation, particularly when entities evolve or previously established states must be reused.
\end{itemize}

\section{Related Work}
\label{sec:related-work}

\subsection{Long-horizon and Agentic Video Generation}
Multi-shot video generation aims to synthesize coherent content across discontinuous yet semantically connected shots. Early visual-storytelling pipelines combine subject-consistent keyframes with motion prediction \citep{zhou2024storydiffusion}, while recent methods mainly follow two directions: backbone-level context extension \citep{guo2025long, qi2025mask, meng2026holocine} and storyboard-driven visual planning \citep{zheng2024videogen, an2026onestory, zhang2026stage, liu2026reca}. The former propagates temporal context through inter-shot attention or segment-level alignment, whereas the latter conditions generation on keyframes, transition pairs, or historical frames.

More recently, agentic frameworks formulate multi-shot generation as an iterative production process, using LLMs to decompose scripts, assign specialized roles, invoke generation tools, and refine outputs through verification \citep{lin2023videodirectorgpt, zhuang2024vlogger, xie2024dreamfactory, hu2024storyagent, wu2025automated, wang2026mavis, xie2026cineagi, liang2025univa, tang2025automv, song2026co}. These approaches improve cross-shot coordination and controllability, but their persistent context remains dominated by visual references, storyboards, character sheets, or other static artifacts, rather than an explicit model of how entity states evolve throughout generation.

\subsection{Memory Mechanisms in Video Generation}
Memory in long video generation is commonly maintained through token- or latent-level context, including streaming caches, sparse routing, and historical latent retrieval \citep{yang2025longlive, yi2025deep, cai2025mixture, hu2026longlive}, or through frame-level keyframes and visual reference buffers \citep{zhang2025storymem, huang2026vimax}. Related world-model approaches retrieve historical latents using continuous camera trajectories \citep{yu2025context, xiao2026worldmem}. These mechanisms largely represent memory as feature caches or visual snapshots, without explicitly modeling entity-state evolution across discontinuous shots.

Recent methods move toward entity-centric memory, but either rely on pre-planned storyboards \citep{zhou2026videomemory} or update memory from generated frames without explicit state-transition modeling \citep{yin2026closed}. In contrast, EvoMA represents memory as structured entity-state sequences and manages them through explicit \textsc{add}, \textsc{update}, \textsc{noop}, and \textsc{retrieve} operations, allowing memory to evolve with generated content while preserving reusable historical states.

\section{Method}
\label{sec:method}

\begin{figure*}[t]
\centering
\includegraphics[width=\textwidth]{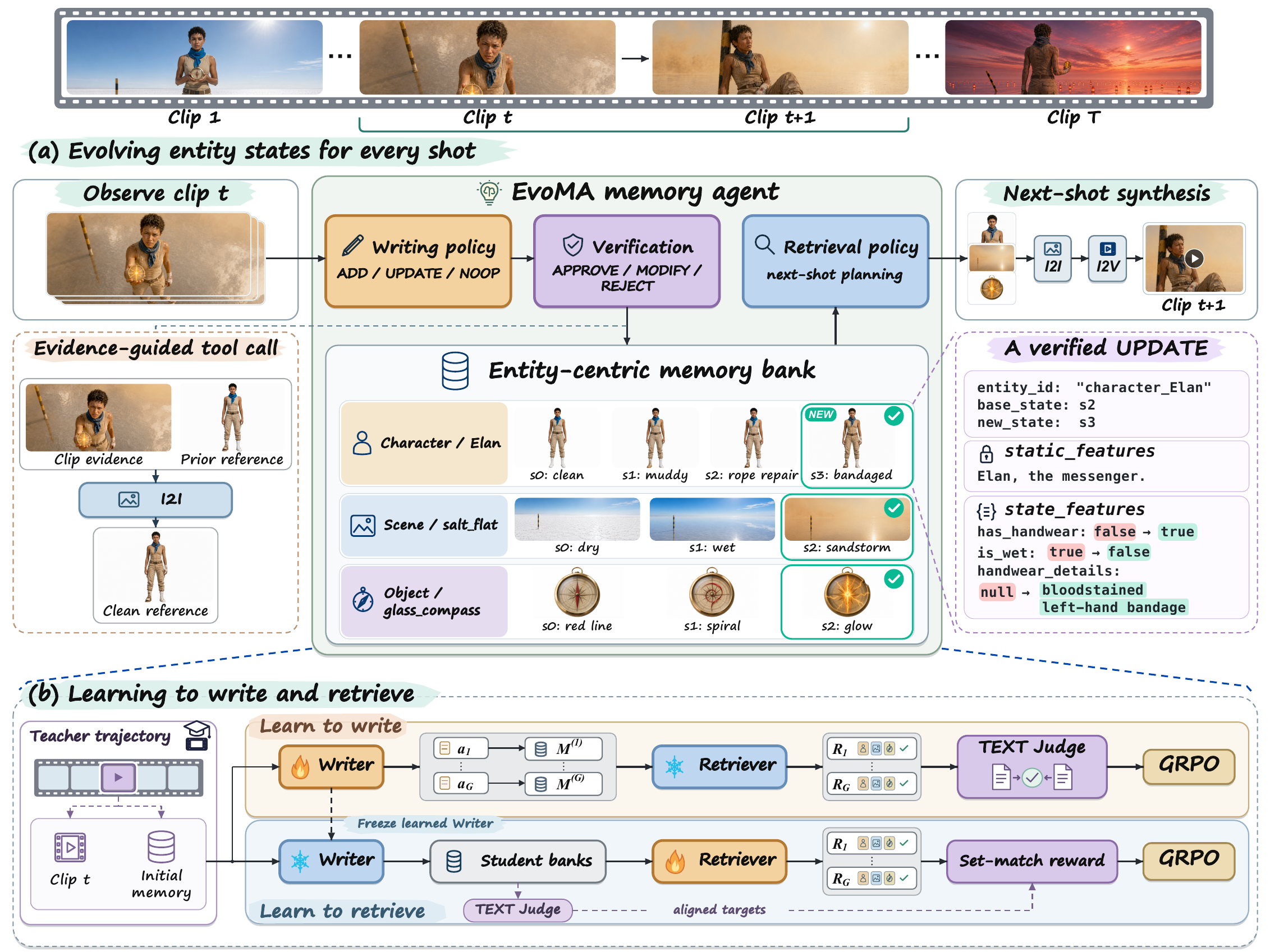}
\caption{\textbf{Overview of EvoMA.} \rev{\textbf{(a) Inference loop:} Given clip $t$, the memory agent proposes state actions (\textsc{add}, \textsc{update}, \textsc{noop}), verifies them (\textsc{approve}, \textsc{modify}, \textsc{reject}) to commit new states with clean references, and retrieves historical states for next-shot synthesis. \textbf{(b) Policy learning:} Using GRPO~\citep{shao2024deepseekmath}, we first train the writer with a frozen retriever and a text judge, and then freeze the writer to build student banks for training the retriever with a judge-aligned set-match reward.}}
\label{fig:overview}
\end{figure*}

EvoMA (Figure~\ref{fig:overview}) formulates long-video memory management as an online decision process over evolving entity states. The framework integrates a structured entity--state representation (Section~\ref{sec:memory}), an evidence-grounded loop (Section~\ref{sec:loop}), and reinforcement-learned writing and retrieval policies (Section~\ref{sec:rl}).

\subsection{Dynamic Entity-Centric Memory}
\label{sec:memory}

\paragraph{Persistent Identities and Reusable States.}
To maintain cross-clip consistency, we decouple an entity's persistent identity from its temporal visual states. An entity $e$ represents a recurring character, scene, or object, while a state captures its specific visual configuration. After processing clip $t$, the memory bank is structured as:
\begin{equation}
\mathcal{M}_{t}=\{m_e\}_{e\in\mathcal{E}_{t}},\qquad
m_e=\bigl(\mathrm{id}_e, c_e, d_e, \mathcal{S}_e\bigr),
\label{eq:memory}
\end{equation}
where $\mathrm{id}_e$ is a unique key, $c_e \in \{\mathrm{character}, \mathrm{scene}, \mathrm{object}\}$ denotes the category, $d_e$ is a canonical \rev{description serving as a fixed identity anchor, }and $\mathcal{S}_e$ is \rev{an append-only} catalog of instantiated visual states.

Each state $s_{e,k}=(k, \delta_{e,k}, \mathcal{I}_{e,k}) \in \mathcal{S}_e$ comprises a local index $k$, \rev{state features $\delta_{e,k}$ specifying mutable visual attributes (e.g., clothing, accessories, lighting) via concise text or structured key-value pairs}, and synthesized reference images $\mathcal{I}_{e,k}$.
A transition produces $s_{e,k}$ by applying attribute changes $\Delta_k$ to an existing base state $s_{e,k_{\mathrm{base}}}$, preserving the entity's identity and all unaffected attributes \rev{(e.g., in Figure~\ref{fig:overview}a, $d_e$ corresponds to {\small\fontencoding{T1}\fontfamily{lmtt}\selectfont static\_features}, while $\Delta_k$ updates {\small\fontencoding{T1}\fontfamily{lmtt}\selectfont state\_features} $\delta_{e,k}$ from {\small\fontencoding{T1}\fontfamily{lmtt}\selectfont base\_state} $s_2$ to {\small\fontencoding{T1}\fontfamily{lmtt}\selectfont new\_state} $s_3$)}.

\paragraph{Disentangled Visual Reference Synthesis.}
Storing raw video frames directly entangles foreground entities with ambient backgrounds, leading to visual artifacts during cross-scene transitions. \rev{We thus synthesize decoupled visual references via an evidence-guided image-to-image (I2I) tool call, where identity $d_e$ and prior reference $\mathcal{I}_{e,k_{\mathrm{base}}}$ preserve invariant appearance while the clip evidence frame and state features $\delta_{e,k}$ inject the state change.} Specifically, character and object references are rendered against clean, neutral backgrounds, whereas scene references capture environmental context without foreground subjects.
Initial states seed $\mathcal{M}_0$, while new states are dynamically extracted from generated clips. Global visual style is governed separately via unified textual conditioning.

\paragraph{Memory Writing.}
After clip generation, the writing policy selects one of three mutually exclusive memory actions for each candidate entity; proposed modifications are verified before being committed (Section~\ref{sec:loop}):
\textsc{Add} registers an unseen entity along with its initial state;
\textsc{Update} records an evolved appearance by appending a new state to the entity's catalog $\mathcal{S}_e$ while preserving its persistent identity $(\mathrm{id}_e, c_e, d_e)$;
and \textsc{Noop} keeps memory intact when observed variations are transient or already faithfully captured.

\paragraph{State Retrieval.}
\rev{Prior to generating the next shot $t+1$, \textsc{Retrieve} queries the updated memory $\mathcal{M}_{t}$ to select relevant historical appearances without altering the bank.}
\rev{For each relevant entity $e$, it selects at most one state $s_{e,k} \in \mathcal{S}_e$, binding the entity's identity anchor $d_e$, state features $\delta_{e,k}$, and visual reference $\mathcal{I}_{e,k}$ to shot prompt $u_{t+1}$ to condition next-shot synthesis.}
This enables EvoMA to recall and reuse historical appearances across discontinuous shots rather than merely propagating the latest frame. 

\subsection{Evidence-Grounded Loop}
\label{sec:loop}

To prevent ephemeral artifacts or rendering flicker from corrupting memory, EvoMA regulates state evolution between consecutive shots through an \textsc{observe--think--act--verify} loop:
\begin{align}
o_t &= \operatorname{Observe}(v_t), && \text{\small [Observe]} \nonumber\\
(\tau_t, a_t) &\sim \pi_{\theta}^{\mathrm{write}}(\cdot\mid x_t), && \text{\small [Think \& Act]} \nonumber\\
\mathcal{M}_t &= \rev{\operatorname{Verify}(a_t, o_t, \mathcal{M}_{t-1})}, && \text{\small [Verify]}
\label{eq:loop}
\end{align}
where decision context $x_t = (o_t, \mathcal{M}_{t-1}, \mathcal{R}_t, u_t)$ unifies observation evidence $o_t$, prior memory $\mathcal{M}_{t-1}$, active \rev{conditioning} references $\mathcal{R}_t$ \rev{(the references used to condition clip $v_t$)}, and current shot request $u_t$.

\paragraph{Observe: Evidence Extraction.}
\rev{To ground transitions in realized video content rather than speculative textual intent, $\operatorname{Observe}(v_t)$ samples representative frames across each second of clip $v_t$. This yields timestamp-indexed visual observation $o_t$, providing temporal evidence for downstream state tracking and verification.}

\paragraph{Think: State Deliberation.}
\rev{Given context $x_t$, the writing policy $\pi_{\theta}^{\mathrm{write}}$ deliberates over observation $o_t$ relative to active references $\mathcal{R}_t$ and prior memory $\mathcal{M}_{t-1}$ to distinguish persistent state transitions (e.g., costume changes or physical injury) from transient shot-level variations (e.g., momentary poses, camera shifts, or rendering flicker). Through deliberation $\tau_t$, it determines whether observed variations instantiate a new entity, evolve from a current base state $s_{e,k_{\mathrm{base}}} \in \mathcal{R}_t$ via attribute mutation $\Delta_k$, or represent negligible drift that should be ignored.}

\paragraph{Act: Candidate Formulation.}
Conditioned on deliberation $\tau_t$, the policy formulates a structured candidate action $a_t$. \rev{For each category $c \in \mathcal{C}$, it either preserves memory via \textsc{noop} or proposes entity-level \textsc{add} and \textsc{update} records specifying target identifier $\mathrm{id}_e$, base state index $k_{\mathrm{base}}$ (for updates), updated state features $\delta_{e,k}$ (capturing $\Delta_k$), and supporting clip timestamps.} Crucially, $a_t$ operates in an isolated proposal buffer; persistent memory $\mathcal{M}_{t-1}$ remains immutable until verification succeeds.

\paragraph{Verify: Multimodal Grounded Verification.}
\rev{To safeguard memory integrity, $\operatorname{Verify}$ audits candidate action $a_t$ by inspecting the frames in $o_t$ at the cited timestamps against historical states in $\mathcal{M}_{t-1}$. The verifier yields \textsc{approve}, \textsc{modify} (recalibrating target/base states or state features), or \textsc{reject} (filtering out ungrounded, transient, or duplicate states), and selects the clearest supporting frame as clip evidence. Upon approval or modification, decoupled reference images $\mathcal{I}_{e,k}$ are rendered from this evidence frame and committed into bank $\mathcal{M}_t$ for subsequent retrieval.}

\subsection{Enhancing the Memory Agent via Reinforcement Learning}
\label{sec:rl}

\rev{While the verification loop prevents ungrounded writes at test time, off-the-shelf VLMs are not calibrated to balance selective state updates against memory preservation or to anticipate which written states will benefit future retrieval.} Following the separation of memory management and utilization in Memory-R1~\citep{yan2026memory}, we decouple the memory agent into two staged policies over multimodal backbones: a writing policy $\pi_{\theta}^{\mathrm{write}}$ and a retrieval policy $\pi_{\phi}^{\mathrm{ret}}$, optimized sequentially.
\paragraph{Single-Shot Localization and Image-Free Rollout.}
To reduce compounding errors and simplify credit assignment over long horizons, policy updates are localized to \emph{single-shot transitions} ($t \to t+1$) mined from \rev{teacher trajectories}. We first optimize the writing policy $\pi_{\theta}^{\mathrm{write}}$ on decision contexts $x_t = (o_t, \mathcal{M}_{t-1}, \mathcal{R}_t, u_t)$ \rev{by sampling $G$ candidate actions $\{a_g\}_{g=1}^G$ to yield candidate banks $\{\mathcal{M}_t^{(g)}\}_{g=1}^G$ directly in textual state-feature space}, deliberately foregoing image generation to avoid synthesis noise and judging latency. Once converged, the \rev{learned} writer $\pi_{\theta^\star}^{\mathrm{write}}$ is frozen to materialize student memory banks $\widetilde{\mathcal{M}}_t$ offline across teacher trajectories. The retrieval policy $\pi_{\phi}^{\mathrm{ret}}$ is subsequently trained on these \rev{materialized student banks} $(u_{t+1}, \widetilde{\mathcal{M}}_t)$ \rev{by sampling candidate reference selections $\{R_g\}_{g=1}^G$}, directly exposing $\pi_{\phi}^{\mathrm{ret}}$ to realistic \rev{student distributions}. Trajectory mining details appear in Appendix~\ref{app:dataset-details}.

\paragraph{Two-Level Decision Structure and Structured Rewards.}

\rev{To decouple credit assignment between action arbitration and state realization, both writing actions and retrieval selections are structured into a unified two-level form} $y=[(g_c,p_c)]_{c\in\mathcal{C}}$, where $\mathcal{C}=\{\mathrm{character},\mathrm{scene},\mathrm{object}\}$, $g_c$ is an arbitration gate, and $p_c$ is a realization payload. Gates are \textsc{noop}/\textsc{write} for writing and \textsc{empty}/\textsc{select} for retrieval; active payloads specify entity-level \textsc{add}/\textsc{update} operations or selected references, respectively. The 3 categories and 2 decision levels yield 6 decoupled optimization units $u=(c,\ell)$, with $\ell\in\{\mathrm{arb},\mathrm{real}\}$. Using curated teacher trajectories, rewards for arbitration and realization are defined as:
\begin{equation}
r_c^{\mathrm{arb}}=2\mathbf{1}[g_c=g_c^\star]-1,\qquad
r_c^{\mathrm{real}}=2\mathbf{1}[g_c^\star=g^+\ \land\ Q_c=1]-1,
\label{eq:rewards}
\end{equation}
where $g^+ \in \{\textsc{write}, \textsc{select}\}$ signifies an active operation target, binary indicator $Q_c \in \{0, 1\}$ evaluates realization correctness\rev{, and $r_c^{\mathrm{real}}$ applies only to active realization payloads ($g_c = g^+$)}. \rev{For memory writing, $Q_c = Q_c^{\mathrm{write}} = E_c \cdot D_c \cdot U_c \cdot J_c$ jointly verifies schema execution ($E_c$), non-duplication ($D_c$), downstream retrieval utility via a frozen retriever ($U_c$), and semantic consistency via a text judge ($J_c$).} \rev{For state retrieval, $Q_c = Q_c^{\mathrm{ret}} = \mathbf{1}[R_{g,c} = R_c^\star]$ computes a set-match reward checking exact agreement between the category-$c$ selected references $R_{g,c} \subseteq R_g$ and the text-judge-aligned target set $R_c^\star$ after target reachability alignment (Appendix~\ref{app:reward-details}).} Both policies are optimized via Group Relative Policy Optimization (GRPO)~\citep{shao2024deepseekmath}, standardizing advantages independently across the decoupled units $u$ with gradients restricted to semantic value tokens (see Appendix~\ref{app:training-details} for the full objective and dynamic sampling, and Appendix~\ref{app:experiment-implementation} for training hyperparameters).

\section{Experiments}
\label{sec:experiments}

\subsection{Experimental Setup}
\label{sec:experiment-setting}

\paragraph{Implementation Details.}
We instantiate EvoMA with Qwen3-VL-8B-Instruct~\citep{bai2025qwen3} as the unified backbone for memory writing ($\pi_\theta^{\mathrm{write}}$), visual verification ($\operatorname{Verify}$), and state retrieval ($\pi_\phi^{\mathrm{ret}}$). 
While EvoMA (Base) operates zero-shot, EvoMA (GRPO) equips the writer and retriever with LoRA~\citep{hu2021lora} adapters trained via GRPO with two-level credit assignment (Section~\ref{sec:rl}). For image generation, we employ GPT Image 2.5 Flare~\citep{openai2026chatgptimages25}. For video generation on \benchlong, MiniMax H3~\citep{minimax2026h3} produces $960\times544$ clips via image-to-video synthesis; for ST-Bench and \benchinter, we standardize on Wan2.2 and Wan2.1, respectively. Appendix~\ref{app:experiment-implementation} details full training and inference parameters.

\paragraph{Evaluation Benchmarks.}
We evaluate EvoMA across both an established community benchmark, ST-Bench~\citep{zhang2025storymem} (30 multi-shot narrative stories, 300 video prompts), and our proposed benchmark, \textbf{\benchname}.
Crucially, ST-Bench cannot validate dynamic memory tracking: its narratives are largely static, devoid of physical state mutations, and its coarse embedding metrics (e.g., ViCLIP~\citep{wang2024internvid}) fail to capture fine-grained transitions, inadvertently rewarding visual stagnation over legitimate state evolution.
To address these limitations, we introduce \textbf{\benchname} to rigorously evaluate entity consistency and dynamic state fidelity across two complementary suites.
(1)~\textbf{\emph{\benchlong.} }~Spanning 32 cases and 384 shots across 8-shot (8 cases), 12-shot (16 cases), and 16-shot (8 cases) multi-shot narratives. It tracks 141 unique entities exhibiting non-monotonic physical and semantic transitions (e.g., costume changes, progressive injuries, tool degradation, and environmental illumination). (2)~\textbf{\emph{\benchinter.} }~Spanning 20 cases and 240 shots simulating streaming video production with 60 sequential user interventions (2--4 edits per case at designated shot boundaries), introducing mid-stream additions, removals, attribute alterations, and explicit corrections without retroactively modifying prior clips.
Initial visual states are grounded in verified reference bundles. Complete inventories appear in Appendix~\ref{app:benchmarks}.

\begin{table}[!t]
\centering
\caption{Quantitative comparison on ST-Bench. We report Aesthetic Quality, Prompt Following, and Cross-shot Consistency ($[0, 1]$, higher is better).}
\label{tab:stbench}
\vspace{6pt}
\small
\setlength{\tabcolsep}{4.5pt}
\begin{tabular}{lccccc}
\toprule
& & \multicolumn{2}{c}{Prompt Following} & \multicolumn{2}{c}{Cross-shot Consistency} \\
\cmidrule(lr){3-4} \cmidrule(lr){5-6}
Method & Aesthetic & Global & Single-shot & Overall & Top-10 \\
\midrule
Wan2.2-T2V & 0.6452 & 0.2174 & \textbf{0.2452} & 0.3937 & 0.4248 \\
StoryDiffusion + Wan2.2-I2V & 0.6085 & 0.2288 & 0.2349 & 0.4600 & 0.4732 \\
IC-LoRA + Wan2.2-I2V & 0.5704 & 0.2131 & 0.2181 & 0.4110 & 0.4296 \\
HoloCine & 0.5653 & 0.2199 & 0.2125 & 0.4628 & 0.5005 \\
StoryMem & 0.6133 & 0.2289 & 0.2313 & 0.5065 & 0.5337 \\
\midrule
EvoMA (GRPO) + Wan2.2-I2V & \textbf{0.6714} & \textbf{0.2420} & 0.2407 & \textbf{0.5357} & \textbf{0.5595} \\
\bottomrule
\end{tabular}
\vspace{-8pt}
\end{table}

\paragraph{Evaluation Metrics.}
On ST-Bench, we follow standard protocol~\citep{zhang2025storymem} reporting LAION aesthetic quality~\citep{huang2024vbench}, along with ViCLIP~\citep{wang2024internvid} for prompt following and cross-shot consistency.
On \benchname, however, evaluating dynamic state transitions requires disentangling immutable identity from evolving state conditions: true consistency demands exhibiting the \emph{correct, intended state} across time while preserving persistent identity. We evaluate shot-initial frames along two orthogonal axes: (1)~\textbf{\emph{Identity Consistency ($I$).} }Determines whether the depicted subject is the same target entity across shots by verifying its invariant identity against its earliest video anchor. (2)~\textbf{\emph{State Alignment ($S$).} }Determines whether the entity's visual state is correct by assessing compliance with current script-mandated conditions, independently of past frames.
A frozen multimodal judge (Qwen3.7-Plus~\citep{qwen37plus}, $T=0$) conducts localized binary evaluations. For offline narrative generation on \benchlong~(Table~\ref{tab:main-isa}), macro-averaging yields the composite \emph{Identity--State Alignment} (ISA) as the mean of $I$ and $S$ per category ($\mathrm{ISA}_c = (I_c + S_c)/2$) and averaged across $\mathcal{C}$ (complete formulation in Appendix~\ref{app:vlm-evaluation}). We also evaluate retrieved reference images using the same ISA aggregation \rev{(for methods with per-shot state reference retrieval across all categories; N/A otherwise)}, with identity assessed against the canonical initial reference bundle.
For interactive streaming on \benchinter~(Table~\ref{tab:interactive-isa}), evaluation focuses on dynamic edited states via State Alignment ($S$). In addition to category-level accuracy, we evaluate \textbf{Onset State Compliance} ($S_\mathrm{onset}$), which measures whether an edit is immediately realized on its onset shot, and \textbf{Temporal State Persistence} ($S_\mathrm{persist}$), which measures whether the edited state persists across subsequent unprompted shots. Protocols are detailed in Appendices~\ref{app:vlm-evaluation} and~\ref{app:interactive-protocol}.

\paragraph{Baselines and Streaming Protocol.}
On ST-Bench, we compare against five story synthesis and personalization baselines: Wan2.2-T2V~\citep{wan2025wan}, StoryDiffusion~\citep{zhou2024storydiffusion}, IC-LoRA~\citep{huang2024context}, HoloCine~\citep{meng2026holocine}, and StoryMem~\citep{zhang2025storymem}.
On \benchname, we benchmark EvoMA against four representative long-video systems: AniMaker~\citep{shi2025animaker}, MovieAgent~\citep{wu2025automated}, ViMax~\citep{huang2026vimax}, and VideoMemory~\citep{zhou2026videomemory}, alongside unoptimized EvoMA (Base). All systems share identical image (GPT Image 2.5 Flare) and video (MiniMax H3) generators on \benchlong, with Gemini-3.6-Flash~\citep{googledeepmind2026gemini36flash} serving as the global planner; VideoMemory's memory agent uses unoptimized Qwen3-VL-8B-Instruct~\citep{bai2025qwen3}, matching our base backbone. For interactive generation on \benchinter, we additionally benchmark against the continuous streaming baseline LongLive 1.0~\citep{yang2025longlive}. To enforce strict causal fairness, interactive methods are evaluated by exposing only the current user instruction and causally generated history at each shot boundary, strictly masking future edits and frames, and standardized on Wan2.1~\citep{wan2025wan} as the shared video generator. VideoMemory is omitted from interactive evaluation because its memory bank fundamentally requires full-storyboard global planning (Appendix~\ref{app:interactive-protocol}).

\subsection{Main Results}
\label{sec:quantitative-results}

\paragraph{Results on ST-Bench.}
As shown in Table~\ref{tab:stbench}, EvoMA achieves state-of-the-art aesthetic quality (0.6714), global prompt following (0.2420), and cross-shot consistency (0.5357). While unconstrained Wan2.2-T2V~\citep{wan2025wan} slightly leads in single-shot text alignment, it suffers a severe drop in cross-shot coherence (0.3937 vs.\ 0.5357), confirming EvoMA's effectiveness on conventional static storyboards.

\begin{table}[!t]
\centering
\caption{Quantitative results on \benchlong. We report ISA on shot-initial frames and reference images ($[0, 1]$, higher is better\rev{; N/A denotes baselines without per-shot state reference retrieval}).}
\label{tab:main-isa}
\vspace{6pt}
\small
\setlength{\tabcolsep}{2.5pt}
\begin{tabular}{lcccccccc}
\toprule
& \multicolumn{4}{c}{First Frame ISA} & \multicolumn{4}{c}{Reference Image ISA} \\
\cmidrule(lr){2-5} \cmidrule(lr){6-9}
Method & Character & Scene & Object & Mean & Character & Scene & Object & Mean \\
\midrule
AniMaker & 0.2812 & 0.3858 & 0.4022 & 0.3564 & N/A & N/A & N/A & N/A \\
MovieAgent & 0.6768 & 0.4075 & 0.4033 & 0.4958 & N/A & N/A & N/A & N/A \\
ViMax & 0.6430 & 0.6125 & 0.5488 & 0.6015 & N/A & N/A & N/A & N/A \\
VideoMemory & 0.5950 & 0.7435 & 0.5001 & 0.6129 & 0.5862 & 0.7326 & 0.3059 & 0.5416 \\
\midrule
EvoMA (Base) & 0.6747 & 0.8532 & 0.7036 & 0.7438 & 0.7380 & 0.8151 & 0.6679 & 0.7403 \\
EvoMA (GRPO) & \textbf{0.7292} & \textbf{0.8698} & \textbf{0.7843} & \textbf{0.7944} & \textbf{0.7951} & \textbf{0.8701} & \textbf{0.8053} & \textbf{0.8235} \\
\bottomrule
\end{tabular}
\vspace{-8pt}
\end{table}

\begin{figure}[!t]
\centering
\includegraphics[width=\textwidth]{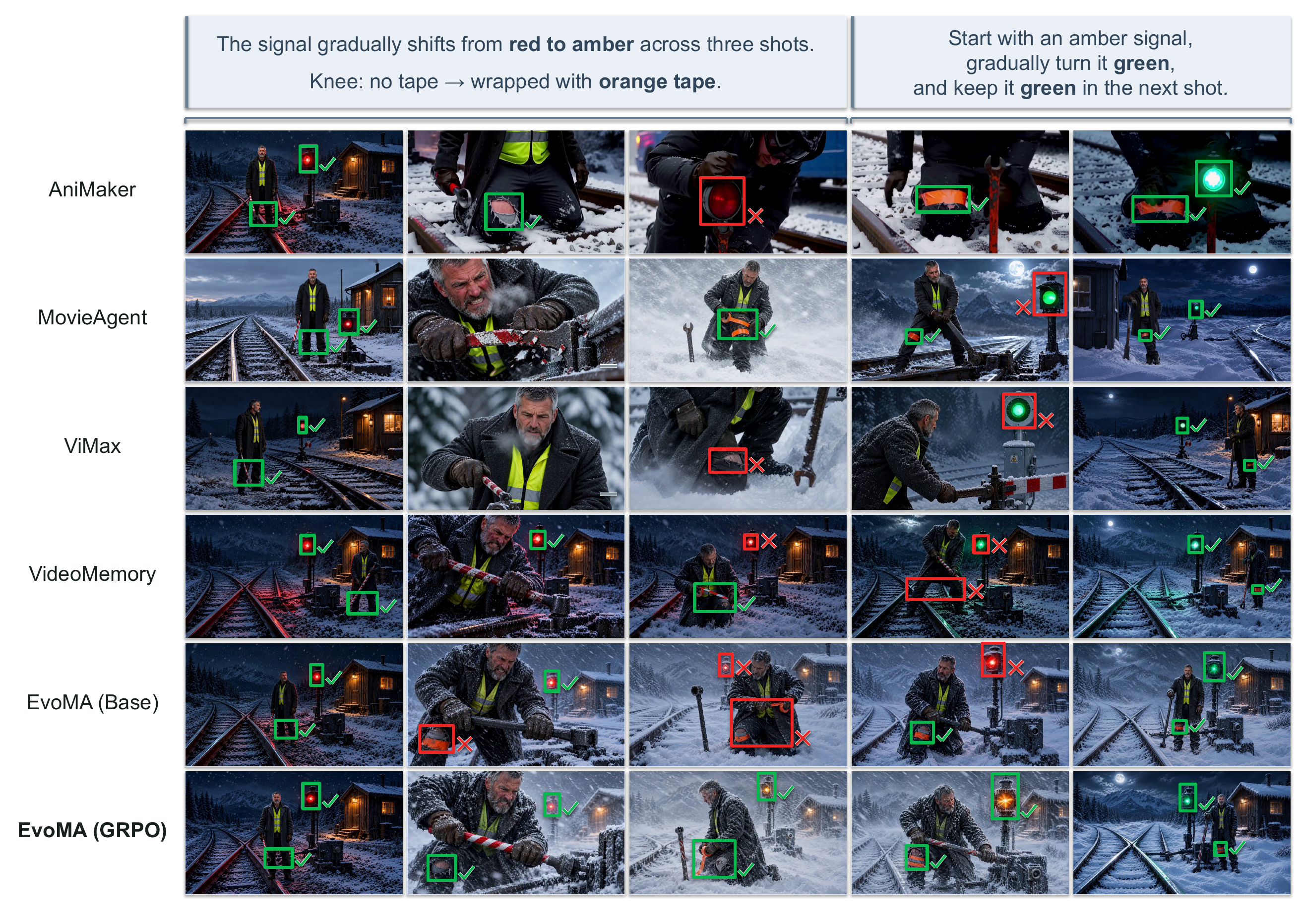}
\caption{\textbf{Narrative state evolution on \benchlong.} Green ($\checkmark$) and red ($\times$) denote compliance and violation in tracking simultaneous entity mutations (signal color progression and character knee tape). While baselines exhibit premature or omitted transitions, EvoMA (GRPO) faithfully coordinates all state changes.}
\label{fig:narrative-qualitative}
\vspace{-3mm}
\end{figure}

\paragraph{Long-Horizon Narrative Generation.}
As summarized in Table~\ref{tab:main-isa}, EvoMA (GRPO) achieves the highest consistency across all entity categories on \benchlong, attaining 0.7944 ISA on shot-initial frames and 0.8235 on reference images. Decomposing metrics into Identity ($I$) and State ($S$) axes (Appendix Table~\ref{tab:main-six}) reveals that our primary advantage stems from dynamic state alignment, reducing the use of outdated states across transitions: baselines like MovieAgent maintain identity by freezing states ($I_C = 0.9692, S_C = 0.3844$), whereas EvoMA elevates state alignment ($S=0.6727, +0.0772$ over Base) while preserving identity. Parallel gains on reference images confirm that policy optimization directly enhances the retrieval of timely visual conditioning to steer generation.

\begin{table}[!t]
\centering
\caption{Quantitative results on \benchinter. We report State Alignment ($S$), $S_\mathrm{onset}$, and $S_\mathrm{persist}$ on shot-initial frames ($[0, 1]$, higher is better).}
\label{tab:interactive-isa}
\vspace{6pt}
\small
\setlength{\tabcolsep}{4.5pt}
\begin{tabular}{lcccccc}
\toprule
Method & Character $S$ & Scene $S$ & Object $S$ & Mean $S$ & $S_\mathrm{onset}$ & $S_\mathrm{persist}$ \\
\midrule
LongLive 1.0 & 0.1507 & 0.0417 & 0.0886 & 0.0937 & 0.0663 & 0.1043 \\
AniMaker & 0.3496 & 0.6531 & 0.5526 & 0.5185 & 0.9321 & 0.3567 \\
MovieAgent & 0.1940 & 0.5422 & 0.4140 & 0.3834 & \textbf{0.9534} & 0.1605 \\
ViMax & 0.2032 & 0.4094 & 0.4667 & 0.3597 & 0.9139 & 0.1430 \\
\midrule
EvoMA (Base) & \textbf{0.9564} & 0.9281 & 0.8553 & 0.9133 & 0.8617 & \textbf{0.9334} \\
EvoMA (GRPO) & 0.9490 & \textbf{0.9417} & \textbf{0.8737} & \textbf{0.9214} & 0.9238 & 0.9205 \\
\bottomrule
\end{tabular}
\vspace{-8pt}
\end{table}

\begin{figure}[!t]
\centering
\includegraphics[width=\textwidth]{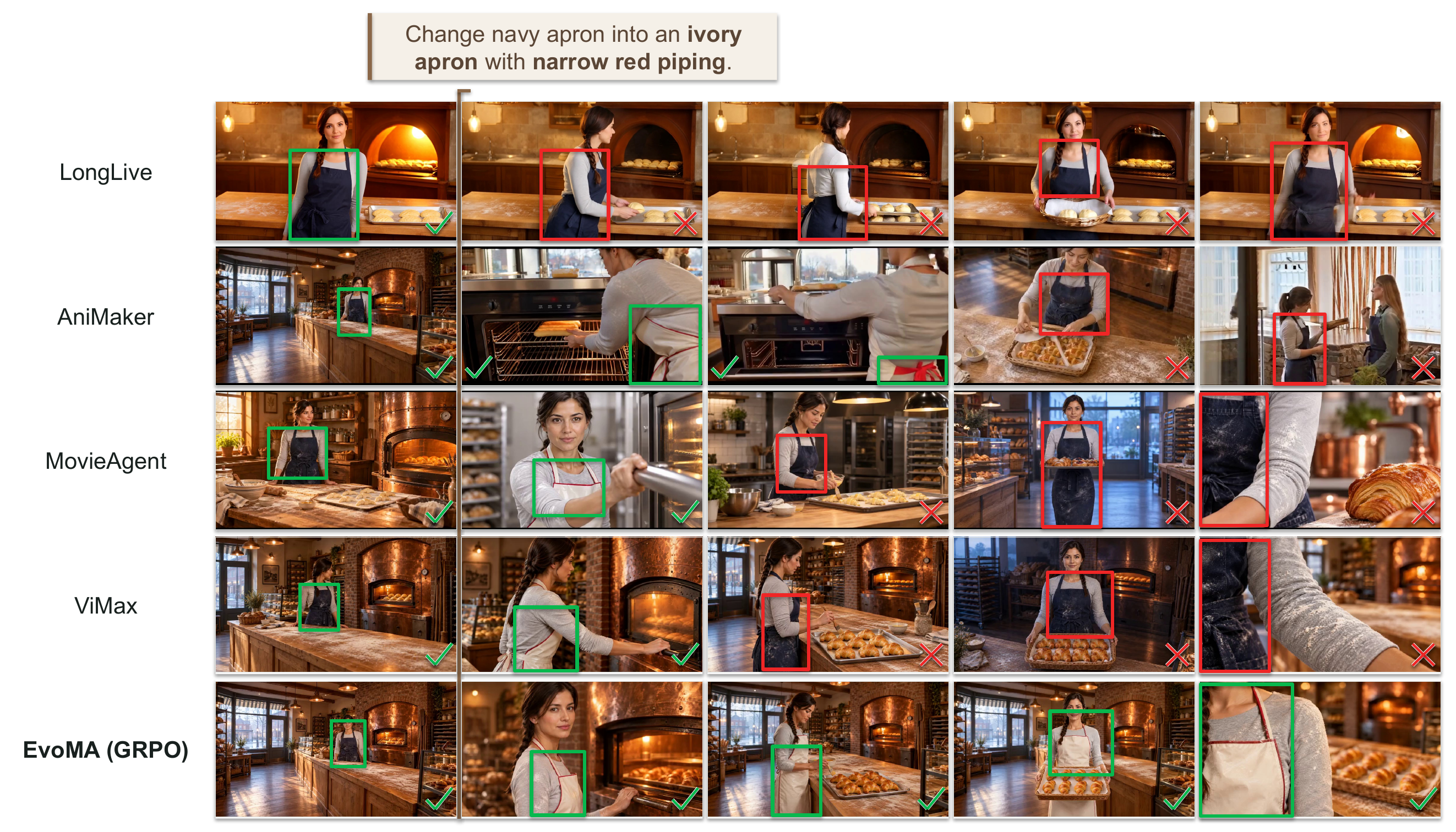}
\caption{\textbf{Interactive state persistence on \benchinter.} Following an edit request, green ($\checkmark$) and red ($\times$) denote success and failure/reversion. While baselines fail at onset or revert in later shots, EvoMA (GRPO) faithfully retains the edited state throughout.}
\label{fig:interactive-qualitative}
\vspace{-3mm}
\end{figure}

\paragraph{Interactive Video Generation.}
Table~\ref{tab:interactive-isa} highlights how memory design governs interactive consistency. Continuous streaming model LongLive fails to reliably execute immediate user edits ($S_\mathrm{onset} = 0.0663$). In contrast, while AniMaker, MovieAgent, and ViMax readily realize onset edits ($S_\mathrm{onset} \ge 0.9139$), their lack of dynamic memory causes temporal persistence to collapse once edit prompts subside ($S_\mathrm{persist} \le 0.3567$). EvoMA resolves this dichotomy, sustaining high persistence ($S_\mathrm{persist} \ge 0.9205$). Because \benchinter{} features sparser transitions and policies were trained offline without interactive rollout tuning, EvoMA (GRPO) performs comparably to Base (0.9214 vs.\ 0.9133 Mean $S$). Identity and ISA results appear in Appendix~\ref{app:interactive-results}.

\paragraph{Qualitative Analysis.}
Qualitative results in Figures~\ref{fig:narrative-qualitative} and~\ref{fig:interactive-qualitative} corroborate our quantitative findings. While baselines struggle with omitted or premature transitions during narrative progression (Figure~\ref{fig:narrative-qualitative}) and suffer from rapid state reversion following interactive edits (Figure~\ref{fig:interactive-qualitative}), EvoMA faithfully tracks concurrent entity mutations and sustains user interventions across extended horizons.

\paragraph{User Study.}
We conduct a blinded, counterbalanced pairwise study with 21 participants (105 comparisons across 8 cases), evaluating character, scene, object, and overall consistency. As shown in Table~\ref{tab:user-study}, EvoMA (GRPO) achieves the highest observed win rates across all four dimensions. Its overall-consistency win rate is 70.7\%, versus VideoMemory's 53.7\% (+17.0 percentage points), with both rates aggregated across each method's comparisons against all other methods. Appendix~\ref{app:user-study} details the viewing protocol and win-rate definition.

\begin{table}[!t]
\centering
\caption{Human evaluation of consistency. We report pairwise win rates (\%, higher is better) from 21 participants and 105 comparisons. Overall consistency is rated separately.}
\label{tab:user-study}
\vspace{6pt}
\small
\setlength{\tabcolsep}{8pt}
\begin{tabular}{lccccc}
\toprule
Consistency & AniMaker & MovieAgent & ViMax & VideoMemory & EvoMA (GRPO) \\
\midrule
Character & 26.2 & 42.9 & 23.8 & 28.6 & \textbf{45.2} \\
Scene & 19.0 & 38.1 & 26.2 & 56.1 & \textbf{58.5} \\
Object & 12.2 & 54.8 & 19.0 & 33.3 & \textbf{56.1} \\
Overall & 14.6 & 51.2 & 28.6 & 53.7 & \textbf{70.7} \\
\bottomrule
\end{tabular}
\vspace{-8pt}
\end{table}

\paragraph{Ablation Studies.}
\label{sec:ablations}
On the matched eight-case subset, sequentially optimizing both policies achieves 0.8176 first-frame ISA, compared with 0.7746 and 0.7738 when optimizing only the writer or retriever. GRPO also outperforms SFT (0.7641), which commits fewer memory states. Verification improves mean first-frame ISA for both Base and GRPO, and the benefit of policy optimization also holds with the alternative Qwen planner. Comprehensive metrics, breakdowns, and memory dynamics are detailed in Appendix~\ref{app:ablation-details}.

\section{Conclusion}
\label{sec:conclusion}

In this paper, we introduced EvoMA, an Evolving Entity Memory Agent that formulates memory management for long-horizon and interactive video generation as an online decision-making process over dynamic entity states. Central to our approach is the explicit disentanglement of persistent entity identities from mutable, reusable visual states across characters, scenes, and objects. By regulating state transitions through an evidence-grounded \textsc{observe--think--act--verify} loop, EvoMA commits only verified visual mutations, reducing the risk that transient artifacts or unsupported observations are incorporated into persistent memory. Furthermore, we optimized the writing and retrieval policies sequentially via GRPO with a two-level decision structure that separates action arbitration from state realization, enabling the agent to learn when to update memory and which historical states to recall. Extensive evaluations on the \benchname~benchmark demonstrate that EvoMA markedly surpasses existing static and planning-based baselines, harmonizing persistent identity retention with accurate dynamic state alignment over extended narrative arcs.

\subsection*{AI use statement}

We used generative AI tools to assist with writing and language polishing, draft portions of the manuscript, and generate synthetic datasets. Specifically, \rev{Gemini-3.8-Flash was used} to generate the narrative scripts for \benchlong. We also used \rev{Gemini-3.5-Flash} to run our video-generation pipeline and collected the resulting execution traces as training data for our memory writing and retrieval policies. The models and data construction, filtering, and verification procedures are described in Section~\ref{sec:experiment-setting} and Appendices~\ref{app:dataset-details} and~\ref{app:benchmarks}. The authors take full responsibility for the final content of this work, including all text, claims, and artifacts produced with the assistance of generative AI.

\subsection*{Ethics statement}

EvoMA aims to support creative video production by improving identity consistency and tracking evolving entity states. These capabilities could also facilitate convincing fabricated narratives, impersonation, and non-consensual depictions. Persistent memory may retain sensitive information in textual descriptions and visual references, while erroneous or stereotypical representations inherited from the underlying models may propagate across subsequent shots. Our visual verification mechanism checks consistency with generated content; it does not establish real-world truth, consent, or content safety. Responsible deployment should therefore include disclosure of synthetic content, safeguards against harmful requests, consent for the use of identifiable individuals, and controls over memory access, retention, and deletion.

Our evaluation focuses on narrative consistency and state alignment, rather than demographic fairness or safety, and improvements on these metrics should not be interpreted as evidence of either. The human evaluation involves 21 participants judging generated visual content, with aggregate results reported in the paper and the rating protocol described in Appendix~\ref{app:user-study}. Participant identifiers should be excluded from any public release of study responses. Any release of scripts, generated media, model adaptations, or execution traces should also undergo review for sensitive content and third-party rights, with data provenance and applicable usage restrictions documented. The use of synthetic training data does not by itself eliminate privacy, bias, or intellectual-property concerns.

\subsection*{Reproducibility statement}

To support reproducibility, Section~\ref{sec:method} describes the memory representation, evidence-grounded control loop, and policy optimization framework. Appendix~\ref{app:method-details} details training-data construction and filtering, reward definitions, and the optimization objective. Section~\ref{sec:experiment-setting} and Appendix~\ref{app:experiment-implementation} document the model configurations, training hyperparameters, hardware, checkpoint selection, and memory-agent inference settings, while Appendix~\ref{app:system-prompts} provides the system prompts for memory writing, verification, and retrieval. Benchmark construction and case inventories are provided in Appendix~\ref{app:benchmarks}; scoring and aggregation rules, the ST-Bench setup, and the interactive evaluation protocol are described in Appendices~\ref{app:vlm-evaluation}, \ref{app:stbench-details}, and~\ref{app:interactive-protocol}, respectively. Appendix~\ref{app:user-study} specifies the human-evaluation interface, response options, and win-rate calculation. These descriptions support replication of the experimental procedure, although exact outputs may vary with stochastic generation and changes to externally hosted models.

\bibliography{iclr2027_conference}
\bibliographystyle{iclr2027_conference}

\clearpage
\appendix
\section{Method and Training Details}
\label{app:method-details}

\subsection{Decision Context Mining and Dataset Statistics}
\label{app:dataset-details}

Training multi-shot video generation end-to-end introduces severe compounding errors and intractable credit assignment over long temporal horizons. To address this, we localize policy updates to \emph{single-shot transitions} ($t \to t+1$). Decision contexts $x_t = (o_t, \mathcal{M}_{t-1}, \mathcal{R}_t, u_t)$ are mined directly from multi-shot narrative video generation trajectories orchestrated by \rev{Gemini-3.5-Flash}~\citep{googledeepmind2026gemini35flash} across 28 training scripts and 4 development scripts (each comprising a 12-shot video).

To prevent cross-shot narrative contamination across splits, contexts are partitioned strictly at the script level. The training corpus encompasses two operational modes:

\textbf{\emph{Material Transitions.} } Teacher mutations are causally linked to subsequent shot continuity, ensuring that newly introduced or modified states are actively utilized in subsequent generation.

\textbf{\emph{Preservation Controls.} } Memories are actively maintained without mutation despite ongoing character actions or minor visual drift, preventing unnecessary memory updates.

Transitions exhibiting unutilized teacher mutations or erroneous operations are strictly filtered out, yielding clean, causally verified decision contexts.

Each 12-shot script provides 11 candidate adjacent-shot transitions for constructing both datasets, giving an initial pool of 308 training transitions and 44 development transitions. Writing contexts undergo additional eligibility checks and manual screening to retain verified teacher updates with traceable links to next-shot references, together with valid no-write preservation controls. This produces 196 training contexts and 31 development contexts for the writing policy. Retrieval is required even when no write is performed, so its dataset also retains contexts in which the memory-update gate skips writing. The target retrieval answers are also manually reviewed and corrected where necessary. After excluding two training contexts with incomplete teacher annotations, the retrieval dataset contains 306 training contexts and 44 development contexts, for a total of 350.

Here, ``image-free'' refers to the absence of image generation during policy-training rollouts. The writing policy still receives visual observations from previously generated clips, while candidate memory updates are evaluated in \rev{textual state-feature space} without synthesizing new reference images.

\subsection{Reward Formulation and Reachability Alignment}
\label{app:reward-details}

\paragraph{Writing Realization Reward ($Q_c^{\mathrm{write}}$).}
For the memory writing policy $\pi_\theta^{\mathrm{write}}$, the realization success indicator $Q_c^{\mathrm{write}} \in \{0, 1\}$ evaluates the quality of proposed memory mutations under category $c \in \mathcal{C} = \{\mathrm{character}, \mathrm{scene}, \mathrm{object}\}$. It is decomposed into four multiplicative factors:
\begin{equation}
Q_c^{\mathrm{write}} = E_c \cdot D_c \cdot U_c \cdot J_c,
\label{eq:app-q-write}
\end{equation}
where $E_c \in \{0, 1\}$ denotes complete deterministic execution requiring strict adherence to formatting constraints, legal target identifiers, and valid attribute schemas; $D_c \in \{0, 1\}$ enforces non-duplication against pre-existing \rev{state features} in entity catalog $\mathcal{S}_e$; $U_c \in \{0, 1\}$ requires downstream reference utility, ensuring newly created states are selected by \rev{the frozen Base retrieval policy} during shot continuity evaluation; and $J_c \in \{0, 1\}$ represents semantic alignment determined by a frozen text judge (\rev{Qwen3.7-Plus}) comparing student mutations against expert teacher targets.

\paragraph{Retrieval Target Reachability Alignment ($Q_c^{\mathrm{ret}}$).}
For the retrieval policy $\pi_\phi^{\mathrm{ret}}$, teacher target reference sets \rev{$R_c^\star$} are initially defined in the teacher's memory bank and may not directly align with indices in the student's materialized memory bank $\widetilde{\mathcal{M}}_t$. Directly supervising against teacher indices would unfairly penalize the retriever for upstream writer discrepancies. We therefore perform offline \emph{target reachability alignment} along three principles:

\textbf{\emph{Pre-Existing States.} } Carry forward invariant indices across narrative trajectories and require exact index matching.

\textbf{\emph{Newly Created States.} } Audited semantically via a frozen text judge (Qwen3.7-Plus) against teacher targets; if a student-created state is verified to be semantically equivalent to a teacher target state, it is remapped to the corresponding student index in $\widetilde{\mathcal{M}}_t$.

\textbf{\emph{Unreachable Categories.} } When the upstream writer omits a necessary state or produces ambiguous matches, the affected category is masked from supervision during training.

Following reachability alignment, the online retrieval reward is deterministically evaluated as \rev{$Q_c^{\mathrm{ret}} = \mathbf{1}[R_{g,c} = R_c^\star]$, where $R_{g,c}$ denotes the category-$c$ subset of candidate selection $R_g$.}

\subsection{Token-Level Value-Span Credit and Policy Optimization}
\label{app:training-details}

\paragraph{Token-Level Value-Span Credit Assignment.}
Standard policy gradient methods assign uniform reward credit across all generated tokens, which dilutes policy gradients with non-semantic formatting tokens (such as JSON keys, brackets, and colons). EvoMA losslessly restricts policy updates strictly to tokens overlapping semantic value spans $\mathcal{T}_i^u$ for each decoupled unit $u = (c, \ell)$:

\textbf{\emph{Arbitration Tokens.} } For $\ell = \mathrm{arb}$, advantages apply exclusively to tokens representing decision keywords (e.g., \textsc{noop}, \textsc{write}, \textsc{empty}, \textsc{select}).

\textbf{\emph{Realization Tokens.} } For $\ell = \mathrm{real}$, advantages apply exclusively to scalar value tokens specifying target entity identifiers, base state indices, and \rev{state features} within the proposal payload.

Syntactic delimiters, schema keys, and structural punctuation are assigned zero policy advantage, focusing gradients entirely on decision-making semantics.

\paragraph{Unit-Specific Advantage Standardization and Policy Objective.}
For each context $x$, we sample a group of $G$ candidate completions $\{y_i\}_{i=1}^G$ from $\pi_{\mathrm{old}}$\rev{, where $y_i = [(g_{i,c}, p_{i,c})]_{c\in\mathcal{C}}$. We use $i$ for the rollout index (denoted by $g$ in Section~\ref{sec:rl}) to distinguish it from the sampled gate $g_{i,c}$.}

\rev{For each decoupled unit $u = (c, \ell)$, let $\mathcal{I}_x^u \subseteq \{1,\dots,G\}$ denote the set of rollout indices eligible for advantage standardization. Eligibility requires a valid structured completion with recoverable semantic token spans, an unmasked supervised category, and an available unit reward. Realization units ($\ell=\mathrm{real}$) additionally require an active sampled gate $g_{i,c}=g^+$, where $g^+=\textsc{write}$ for writing and $g^+=\textsc{select}$ for retrieval. Incorrect predictions remain eligible when these conditions hold; eligibility does not require a positive reward. The unit advantage $A_{x,i}^u$ is standardized independently over this set:}
\begin{equation}
A_{x,i}^{u}=
\begin{cases}
\dfrac{r_{x,i}^{u}-\mu_x^u}{\sigma_x^u+\epsilon_{\mathrm{num}}},
& \text{if }i\in\mathcal{I}_x^u,\ |\mathcal{I}_x^u|\geq2,\ \sigma_x^u>0,\\[6pt]
0, & \text{otherwise},
\end{cases}
\label{eq:app-advantage}
\end{equation}
where $\mu_x^u$ and $\sigma_x^u$ denote the sample mean and standard deviation of rewards $\{r_{x,i}^u\}_{i \in \mathcal{I}_x^u}$, and $\epsilon_{\mathrm{num}} = 10^{-6}$ ensures numerical stability. The per-token importance sampling ratio and clipped surrogate advantage are defined as:
\begin{equation}
\rho_{i,k}(\vartheta) = \frac{\pi_\vartheta(y_{i,k} \mid x, y_{i,<k})}{\pi_{\mathrm{old}}(y_{i,k} \mid x, y_{i,<k})},\qquad
f(\rho, A) = \min\bigl(\rho A,\, \operatorname{clip}(\rho, 1-\varepsilon, 1+\varepsilon) A\bigr),
\label{eq:app-ratio}
\end{equation}
where $\varepsilon = 0.2$ denotes the clipping threshold. The overall policy objective $\mathcal{J}(\vartheta)$ over trainable parameters $\vartheta \in \{\theta, \phi\}$ is then formulated as:
\begin{equation}
\mathcal{J}(\vartheta)
=\mathbb{E}_{x \sim \mathcal{D},\, \{y_i\} \sim \pi_{\mathrm{old}}}\!
\Biggl[\,
\frac{1}{G}\sum_{i=1}^{G}\sum_u
\frac{\omega_{i}^{u}}{\max(1,|\mathcal{T}_{i}^{u}|)}
\sum_{k\in\mathcal{T}_{i}^{u}}
f\!\left(\rho_{i,k}(\vartheta),A_{x,i}^{u}\right)
-\beta\,\mathbb{D}_{\mathrm{KL}}\bigl[\pi_\vartheta \parallel \pi_0\bigr]
\Biggr],
\label{eq:app-grpo}
\end{equation}
where $\omega_i^u$ balances positive action and state preservation across categories (detailed below), and $\beta = 0.01$ regularizes policy divergence from the raw base model $\pi_0$.

\paragraph{Category Objective Mass and Loss Weighting.}
Let $\mathcal{C}_+$ denote the set of supervised entity categories where the teacher target requires active mutation or selection (\textsc{write} or \textsc{select}), and let $\mathcal{C}_0$ denote categories where the teacher target dictates preservation (\textsc{noop} or \textsc{empty}). Across the ordered categories $(\mathrm{character}, \mathrm{scene}, \mathrm{object})$, category priority vectors are defined as:
\begin{equation}
\boldsymbol{a}^+ = (1.0,\, 2.0,\, 1.5),\qquad
\boldsymbol{a}^0 = (2.0,\, 1.0,\, 1.5).
\label{eq:app-category-priorities}
\end{equation}
The preservation scale factor $\lambda_0$ balances gradient updates between positive actions and state preservation:
\begin{equation}
\lambda_0 = 
\begin{cases}
0.3, & \mathcal{C}_+ \ne \emptyset,\\
1.0, & \mathcal{C}_+ = \emptyset.
\end{cases}
\label{eq:app-lambda-zero}
\end{equation}
The objective mass $m_c$ for category $c$ is computed by normalizing priority weights within each active target set:
\begin{equation}
m_c = 
\begin{cases}
\dfrac{a_c^+}{\sum_{d \in \mathcal{C}_+} a_d^+}, & c \in \mathcal{C}_+,\\[10pt]
\dfrac{\lambda_0 a_c^0}{\sum_{d \in \mathcal{C}_0} a_d^0}, & c \in \mathcal{C}_0,\\[10pt]
0, & \text{masked categories}.
\end{cases}
\label{eq:app-objective-mass}
\end{equation}
For each sampled completion $y_i$, category mass $m_c$ is partitioned across \rev{the arbitration ($\ell=\mathrm{arb}$) and realization ($\ell=\mathrm{real}$) units according to the sampled gate decision $g_{i,c}$:}
\begin{equation}
\rev{\bigl(\omega_i^{c,\mathrm{arb}},\,\omega_i^{c,\mathrm{real}}\bigr)} = 
\begin{cases}
(m_c / 2,\, m_c / 2), & g_{i,c} \in \{\textsc{write},\,\textsc{select}\},\\[4pt]
(m_c,\, 0), & g_{i,c} \in \{\textsc{noop},\,\textsc{empty}\}.
\end{cases}
\label{eq:app-unit-weights}
\end{equation}
\rev{These unit weights $\omega_i^u = \omega_i^{c,\ell}$ allocate category mass across the two decision levels as post-advantage loss multipliers in the policy objective $\mathcal{J}(\vartheta)$ (Equation~\ref{eq:app-grpo}).}

\paragraph{Dynamic Group Sampling.}
Because different entity categories converge at different rates during RL training, uniformly successful or failed prompts frequently produce zero reward variance, leading to wasted gradient updates. To maintain informative learning signals throughout training, we employ dynamic group sampling~\citep{yu2025dapo}. A sampled prompt group $x$ of $G$ completions is accepted into the active batch only when at least one valid unit exhibits non-zero reward variance:
\begin{equation}
\operatorname{Accept}(x) = \mathbf{1}\left[\exists u:\ |\mathcal{I}_x^u| \ge 2 \ \land\ \sigma_x^u > 0\right].
\label{eq:app-dynamic-sampling}
\end{equation}
Candidate groups are resampled under a bounded budget until a batch of $B = 16$ informative groups is assembled.

\section{Additional Experimental Implementation Details}
\label{app:experiment-implementation}

We instantiate both the memory writing policy $\pi_\theta^{\mathrm{write}}$ and state retrieval policy $\pi_\phi^{\mathrm{ret}}$ with Qwen3-VL-8B-Instruct as the shared base multimodal backbone. Both policies are trained with separate LoRA adapters (rank $r = 32$, $\alpha = 32$, dropout $= 0$) attached to language linear modules, while the base backbone weights remain frozen. Both policies are trained on $4\times$ NVIDIA H800 GPUs using bfloat16 mixed precision and optimized via AdamW~\citep{loshchilov2017decoupled} under GRPO with two-level credit assignment. We employ Qwen3.7-Plus as the frozen semantic text evaluator for evaluating candidate state realization alignment and target reachability (Appendix~\ref{app:reward-details}). Table~\ref{tab:experiment-training} provides the complete training hyperparameter configurations.

The writer adapter is trained over 60 rollout steps (120 optimizer steps), and the checkpoint after 50 rollout steps is selected based on dev-set reward. For the retrieval policy, this writer checkpoint is frozen to materialize student memory banks offline for the 306 training and 44 development contexts described in Appendix~\ref{app:dataset-details}. Across these 350 contexts, materialization invokes the frozen writer once for 263 contexts and reuses the captured memory bank without a writer call for the remaining 87. Retriever training proceeds for 25 rollout steps (50 optimizer steps), selecting the checkpoint after 25 rollout steps based on development-set reward, full-reward rate, and schema validity.

\begin{table}[!t]
\centering
\small
\caption{Hyperparameter configurations for memory writing and retrieval policy training.}
\label{tab:experiment-training}
\vspace{6pt}
\begin{tabular}{lcc}
\toprule
Hyperparameter & Memory Writer ($\pi_\theta^{\mathrm{write}}$) & State Retriever ($\pi_\phi^{\mathrm{ret}}$) \\
\midrule
Base Backbone & Qwen3-VL-8B-Instruct & Qwen3-VL-8B-Instruct \\
Adapter Type & LoRA (language linear layers) & LoRA (language linear layers) \\
LoRA Rank ($r$) / Alpha ($\alpha$) & 32 / 32 & 32 / 32 \\
LoRA Dropout & 0.0 & 0.0 \\
Optimizer & AdamW & AdamW \\
Learning Rate & $2 \times 10^{-5}$ & $2 \times 10^{-5}$ \\
AdamW $\beta_1, \beta_2$ / Weight Decay & $(0.9, 0.95)$ / 0.0 & $(0.9, 0.95)$ / 0.0 \\
Accepted Groups / Samples per Group & 16 / 8 & 16 / 8 \\
Updates per Rollout Batch & 2 & 2 \\
GRPO Clipping ($\varepsilon$) / KL Weight ($\beta$) & 0.2 / 0.01 & 0.2 / 0.01 \\
Gradient Norm Clip & 1.0 & 1.0 \\
Sampling Temperature / Top-$p$ & 1.0 / 0.95 & 1.0 / 0.95 \\
Max Response Tokens & 1536 & 512 \\
Rollout Steps / Optimizer Steps & 60 / 120 & 25 / 50 \\
Hardware & $4\times$ NVIDIA H800 & $4\times$ NVIDIA H800 \\
Deployed Checkpoint (Rollout Step) & 50 & 25 \\
\bottomrule
\end{tabular}
\end{table}

\paragraph{Memory-Agent Inference.}
In the default inference configuration, the global planner, memory writer, verifier, and retriever use temperature $T=0$. When a clip is processed for memory writing, four frames are sampled per second at offsets of $0.10$, $0.40$, $0.60$, and $0.90$ seconds and arranged into a $2\times2$ mosaic for each second. The writer receives these mosaics together with relevant memory references and textual context. For each proposed write, the verifier receives up to six of the most recent frames from the cited seconds, together with relevant historical state references. Verification is performed by the unadapted base model.

\section{Benchmark Construction and Case Inventories}
\label{app:benchmarks}

\subsection{\benchlong~Suite Design}
All 32 scripts in the \benchlong~suite were generated using Gemini-3.8-Flash~\citep{googledeepmind2026gemini38flash}. Across these cases, 8 stories contain 8 shots, 16 contain 12 shots, and 8 contain 16 shots, yielding 384 shots. Across the benchmark, 141 unique entities are tracked across 489 physical and semantic states. The initial visual reference bundle contains 245 validated images (3 views per character, 1 primary image per scene or object). Table~\ref{tab:longvideo-inventory} provides the case inventory.

\begin{table}[!t]
\centering
\small
\setlength{\tabcolsep}{6pt}
\caption{Inventory of the 32 test cases in the \benchlong~suite.}
\label{tab:longvideo-inventory}
\vspace{6pt}
\begin{tabular}{cp{0.52\linewidth}ccc}
\toprule
Case & Title & Shots & Entities & States \\
\midrule
1 & The Railway Switchman's Midnight Blizzard & 8 & 4 & 11 \\
2 & The Copper Etcher's Acid Darkroom & 8 & 4 & 12 \\
3 & The Canal Lock's Tandem Haul & 8 & 5 & 17 \\
4 & The Windmaster of the Cliff Weather Station & 8 & 3 & 10 \\
5 & The Kiln Masters at the Firing Chamber & 8 & 4 & 10 \\
6 & The Core Sampler in the Geological Trench & 8 & 3 & 13 \\
7 & The Quenching Partners at the Blacksmith Forge & 8 & 6 & 17 \\
8 & The Escapement Tuner atop the Clock Tower & 8 & 4 & 13 \\
9 & The Leaking Janitor of the Neon Aquarium & 12 & 3 & 13 \\
10 & The Crack Archivist on the Bone Bridge & 12 & 3 & 14 \\
11 & The Wind-Kite Conservators of the Clock Tower & 12 & 6 & 14 \\
12 & The Mud Rescue of the Rainforest Radio & 12 & 4 & 16 \\
13 & The Backlit Magician of the Hourglass Courtyard & 12 & 3 & 11 \\
14 & The Route Keepers of the Floating Archive & 12 & 7 & 14 \\
15 & The Afterimage Tailor Duel Under the Moonlight & 12 & 4 & 13 \\
16 & The Raging Tides of the Star Ferry Lantern Race & 12 & 5 & 17 \\
17 & The Ice Sculptor in the Salt-Brine Cold Storage & 12 & 4 & 18 \\
18 & Dual Watch at the Forest Fire Lookout & 12 & 5 & 15 \\
19 & The Boiler Mechanic in the Locomotive Pit & 12 & 3 & 13 \\
20 & Reassembling Sherds in the Archaeological Tent & 12 & 6 & 18 \\
21 & Emergency Descent of the Deep-Mine Hoist Cage & 12 & 6 & 22 \\
22 & The Glassblower's Ribbed Lantern Globe & 12 & 3 & 15 \\
23 & Ice Core Drilling at the Glacier Station & 12 & 5 & 14 \\
24 & The Letterpress Master's Multi-Color Run & 12 & 6 & 15 \\
25 & The Cableway Mechanic at the Chasm Station & 16 & 4 & 19 \\
26 & Water Quality Surveyors in the Shallow Mangrove & 16 & 5 & 24 \\
27 & The Flying-Wing Tester in the Vintage Wind Tunnel & 16 & 3 & 15 \\
28 & The Navigation Trio on the Stormy Bridge & 16 & 7 & 21 \\
29 & The Peat Carbon Analyst at the Wetland Station & 16 & 3 & 13 \\
30 & Valve Inspectors at the Geothermal Wellhead & 16 & 5 & 20 \\
31 & The Cellar Masters and the Oak Tun & 16 & 5 & 19 \\
32 & The Bow De-Icer on the Arctic Icebreaker & 16 & 3 & 13 \\
\bottomrule
\end{tabular}
\end{table}

\subsection{\benchinter~Suite and Streaming Edits}
The \benchinter~suite contains 20 stories with 12 shots each (240 shots per method) paired with 60 scripted user edits (Table~\ref{tab:interactive-inventory}). Across the interactive suite, 83 total entities and 134 states are tracked (accounting for entities and states introduced or modified mid-stream through user interventions). The initial visual bundle comprises 74 entities and 122 reference images, with 9 additional entities introduced mid-stream across subsequent intervention shots.

\begin{table}[!t]
\centering
\small
\setlength{\tabcolsep}{4pt}
\caption{Inventory of the 20 test cases and intervention schedules in \benchinter.}
\label{tab:interactive-inventory}
\vspace{6pt}
\begin{tabular}{cp{0.36\linewidth}cccc}
\toprule
Case & Title & Entities & States & Edits & Intervention Shots (0-based) \\
\midrule
1 & Midnight at the Bakery & 4 & 6 & 2 & 3, 7 \\
2 & Cable-Car Repairs Above the Valley & 4 & 6 & 2 & 3, 7 \\
3 & Duet After the Rain & 7 & 9 & 2 & 3, 7 \\
4 & Measuring the Desert Find & 4 & 6 & 2 & 3, 7 \\
5 & Dawn at the Fish Market & 4 & 5 & 2 & 3, 7 \\
6 & Three Changes at the Glassworks & 4 & 6 & 3 & 2, 5, 8 \\
7 & Night Train Through Changing Scenery & 4 & 7 & 3 & 2, 5, 8 \\
8 & Closing Time at the Museum & 5 & 8 & 3 & 2, 5, 8 \\
9 & Testing the Coastal Prototype & 4 & 6 & 3 & 2, 5, 8 \\
10 & The Garden Path After Rain & 3 & 6 & 3 & 2, 5, 8 \\
11 & Rehearsal on Ice & 4 & 6 & 3 & 2, 5, 8 \\
12 & The Tea House Above the Snowline & 5 & 8 & 3 & 2, 5, 8 \\
13 & The Lost-and-Found Inventory & 3 & 6 & 3 & 2, 5, 8 \\
14 & Changes on the Open-Air Stage & 5 & 7 & 3 & 2, 5, 8 \\
15 & Maintenance in the Aquarium Tunnel & 4 & 6 & 3 & 2, 5, 8 \\
16 & Midnight at the Neon Laundromat & 4 & 7 & 4 & 2, 4, 6, 8 \\
17 & Waiting at the Rural Bus Stop & 4 & 8 & 4 & 2, 4, 6, 8 \\
18 & A Changing Sky Above the Forge & 4 & 7 & 4 & 2, 4, 6, 8 \\
19 & Tending the Lunar Greenhouse & 3 & 7 & 4 & 2, 4, 6, 8 \\
20 & Rescue in the Flooded Library & 4 & 7 & 4 & 2, 4, 6, 8 \\
\bottomrule
\end{tabular}
\end{table}

\FloatBarrier
\section{Evaluation Protocols and Metrics}
\label{app:vlm-evaluation}

\subsection{Evaluation Overview and Shared Scoring Rules}
\label{app:evaluation-overview}
We evaluate generated shot-initial frames and the conditioning references actually selected for generation. The former measures identity consistency and state alignment in the generated output, while the latter diagnoses the suitability of the reference inputs. Both evaluations report identity ($I$) and state ($S$) scores, but use different identity anchors. For interactive generation, we evaluate identity consistency alongside immediate compliance with user edits and their persistence across subsequent shot openings.

\begin{center}
\small
\begin{tabular}{@{}>{\raggedright\arraybackslash}p{0.23\linewidth}>{\raggedright\arraybackslash}p{0.34\linewidth}>{\raggedright\arraybackslash}p{0.36\linewidth}@{}}
\toprule
Evaluation input & Identity comparison & State comparison \\
\midrule
Generated shot-initial frame & Same-method, earliest clear frame of the entity & Expected state at the current shot opening \\
Selected reference image & Canonical initial reference of the entity & State required at the conditioned shot opening \\
Interactive shot-initial frame & Same-method, earliest clear frame within the entity's lifetime & Active, applicable user-edit requirements \\
\bottomrule
\end{tabular}
\end{center}

Evaluations use the frozen Qwen3.7-Plus judge with temperature $T=0$. Each scoring request concerns one target entity or edit target on one axis. A \textit{match} receives 1; a conflict or unobservable required property receives 0. State matching requires visible support for all listed applicable requirements. Applicability is determined by the evaluation annotations: an annotated N/A item is excluded, whereas missing or ambiguous visual evidence for an applicable item does not receive an exemption. API failures remain pending and are not converted into zero scores. The scoring criteria are shared; the input construction and applicability rules for each evaluation are specified below.

\subsection{Shot-Initial Frame Evaluation}
\label{app:first-frame-evaluation}
\paragraph{Frame Extraction and Identity Anchors.}
We evaluate the first decoded frame of each generated shot, rather than its conditioning image or a later selected frame. For identity consistency, the current frame $F$ is compared with the target entity's earliest clearly identifiable shot-initial frame $A$ within the same method's generated story. Anchors are visually selected before scoring and are not changed in response to judge scores. The anchor shot and preceding shots are excluded from that entity's identity evaluation; identity is also excluded where no clear anchor exists or the original identity annotation is not applicable. These exclusions do not change the state-evaluation scope.

\paragraph{Identity and State Judgments.}
Identity scoring asks whether the target remains the same person, place, or object, allowing the annotated state changes. State scoring compares $F$ with the annotated state expected at the current shot opening. Its scoring request contains the current image and expected state, without the anchor image or a sequence of past-state images. Consequently, identity consistency measures preservation relative to the method's own generated entity, whereas state alignment measures agreement with the script. The six category-specific scoring prompts are provided in Appendix~\ref{app:first-frame-judge-prompts}.

\paragraph{Presence and Target Localization.}
The identity and state evaluations share a target-presence result. In scenes requiring disambiguation, fixed entity identifiers, an entity roster, and textual location hints with their supporting reasons identify the target. A presence conflict sets applicable identity and state scores to zero. Otherwise, the corresponding axis judge evaluates the available evidence. State requests include only current-frame localization information; identity requests may include both anchor and current-frame localization. These hints identify the subject and do not replace visual evidence of its state.

\subsection{Conditioning Reference Evaluation}
\label{app:reference-evaluation}
\paragraph{Evaluation Inputs and Targets.}
We evaluate the actual entity reference images supplied to the image generator for each shot. References are assigned to benchmark entities using registered identities or audited provenance mappings; auxiliary assets that do not represent a benchmark entity are excluded. Reference identity compares the selected image $C$ with the entity's canonical initial reference $A_0$ from the benchmark bundle, using the front view for characters and the primary view for scenes and objects. Reference state scoring receives $C$ and the annotated state required at the conditioned shot opening, without $A_0$ as a state target. Thus, a changed state may remain identity-consistent while differing from its initial appearance.

\paragraph{Multiple Views and Missing References.}
For a character state version, we retain the front view when it was actually selected; otherwise, we retain the actually selected alternative views. We then remove pixel-identical references within each entity--shot item. The remaining reference images receive equal weight, as formalized in Appendix~\ref{app:isa-aggregation}. This is image-level averaging after view selection and deduplication, rather than necessarily equal weighting of state versions. An applicable entity--shot item with no attributable reference receives zero; state items without applicable annotated requirements remain N/A. Reference scores therefore reflect both reference availability and the identity and state alignment of the selected images.

\subsection{Hierarchical Aggregation and ISA}
\label{app:isa-aggregation}
Let $x_{vtec}^{X,d}\in[0,1]$ denote the score for story $v$, shot $t$, entity $e$, category $c\in\mathcal{C}=\{\mathrm{character},\mathrm{scene},\mathrm{object}\}$, axis $X\in\{I,S\}$, and evaluation domain $d\in\{\mathrm{frame},\mathrm{ref}\}$. An applicable frame score is binary. For references, let $\mathcal{R}_{vtec}$ contain the images retained after view selection and pixel deduplication, and let $z_r^X\in\{0,1\}$ be the score for image $r$. The entity--shot reference score is
\begin{equation}
x_{vtec}^{X,\mathrm{ref}}=
\begin{cases}
\displaystyle\frac{1}{|\mathcal{R}_{vtec}|}\sum_{r\in\mathcal{R}_{vtec}}z_r^X,
& |\mathcal{R}_{vtec}|>0,\\[6pt]
0, & |\mathcal{R}_{vtec}|=0,
\end{cases}
\label{eq:app-reference-score}
\end{equation}
for applicable items only. This score may be fractional even though individual image judgments are binary.

For each domain and axis separately, let $\mathcal{E}_{vtc}^{X,d}$ contain applicable entities, $\mathcal{T}_{vc}^{X,d}$ contain shots with at least one applicable entity, and $\mathcal{V}_{c}^{X,d}$ contain stories with applicable shots. We compute
\begin{equation}
X_{vc}^{d}=\frac{1}{|\mathcal{T}_{vc}^{X,d}|}
\sum_{t\in\mathcal{T}_{vc}^{X,d}}
\frac{1}{|\mathcal{E}_{vtc}^{X,d}|}
\sum_{e\in\mathcal{E}_{vtc}^{X,d}}x_{vtec}^{X,d},
\qquad
X_c^{d}=\frac{1}{|\mathcal{V}_{c}^{X,d}|}
\sum_{v\in\mathcal{V}_{c}^{X,d}}X_{vc}^{d}.
\label{eq:app-macro-agg}
\end{equation}
This hierarchy gives equal weight to applicable entities within a shot, applicable shots within a story, and stories within a category. It is not a pooled average over all entity--shot items. The category-level and overall \emph{Identity--State Alignment} (ISA) scores are
\begin{equation}
\mathrm{ISA}_c^{d}=\frac{I_c^{d}+S_c^{d}}{2},
\qquad
\mathrm{ISA}^{d}=\frac{1}{3}\sum_{c\in\mathcal{C}}\mathrm{ISA}_c^{d}.
\label{eq:isa}
\end{equation}
We report the two domains separately. ISA is the arithmetic mean of identity and state scores, not the fraction of items for which both judgments are simultaneously correct. The applicable sets for $I$ and $S$ can differ, including because of identity-anchor exclusions.

\subsection{Interactive Identity, Edit Compliance, and Persistence}
\label{app:interactive-evaluation}
\paragraph{Evaluation Scope and Boundary Frames.}
Interactive evaluation measures identity consistency across benchmark entities, including entities introduced or replaced by user edits, and state alignment with active user-edit requirements. Identity is evaluated on script-applicable shot openings within each entity's lifetime; state evaluation is restricted to edit targets and does not separately score unedited background entities. Generation-time visibility and edit-delivery rules are specified in Appendix~\ref{app:interactive-protocol}.

For separately generated clips, we use decoded frame 0. For continuous LongLive outputs, we extract the first decoded frame at each audited prompt-switch boundary. The saved latent-to-output mapping places a boundary at latent index $L>0$ at output-frame index $4L-3$ (both zero-based). Frames are decoded sequentially to avoid approximate keyframe seeking. For state scoring, the judge receives the actual boundary frame, target-localization text, and applicable edit requirements, without memory-bank or reference images.

\paragraph{Identity Anchors and Entity Lifetimes.}
Interactive identity evaluation reuses the frozen category-specific identity prompts in Appendix~\ref{app:first-frame-judge-prompts}. Each entity is anchored to its earliest clearly identifiable shot-initial frame within its lifetime in the same method's output. Added entities enter at their effective edit boundary, and removed entities leave the identity-evaluation scope. A physical replacement ends the old entity's lifetime and starts a new identity track; clothing, hair, weather, lighting, and water-level changes preserve the existing track. Named groups are evaluated as groups rather than by matching individual members. Anchors are fixed before scoring, and their selection does not require successful realization of the requested edit. The anchor shot and preceding shots are excluded; entities with no clear anchor receive N/A for identity. On subsequent applicable shots, an absent target or unobservable identity receives zero. These identity exclusions do not alter state evaluation.

\paragraph{Identity Aggregation and ISA.}
We aggregate identity judgments using the entity--shot--story hierarchy in Appendix~\ref{app:isa-aggregation}, excluding N/A items and stories with no applicable identity items in the category. Mean $I$ is the arithmetic mean across the three categories. Interactive ISA combines each category's identity score with its edited-state score as $\mathrm{ISA}_c=(I_c+S_c)/2$, and Mean ISA averages the three category scores. Identity covers a broader entity set than edited-state evaluation, so ISA summarizes the two axes over their respective applicable sets; it does not measure simultaneous identity and state success on a shared set of items.

\paragraph{Edited-State Requirements.}
All applicable requirements of a new edit must be visible at its onset boundary, with no grace period. Later shots are evaluated only for predeclared applicable requirements, and a superseded requirement ceases to be evaluated after its replacement takes effect. For removal edits, absence is successful only when the relevant inspection region is visible; an occluded or cropped region is unobservable.

\paragraph{Hierarchical State Score.}
For method $m$, let $y_i(m)\in\{0,1\}$ be the score for an applicable edit-target item $i=(v,t,u)$ in category $c$. We apply the entity/target--shot--story hierarchy of Appendix~\ref{app:isa-aggregation} to these edited-state items. Let $\mathcal{U}_{vtc}$ be the applicable edit targets, $\mathcal{T}_{vc}$ the applicable shots, and $\mathcal{V}_c$ the applicable stories. Each item has weight
\begin{equation}
w_i=\frac{1}{3\,|\mathcal{V}_c|\,|\mathcal{T}_{vc}|\,|\mathcal{U}_{vtc}|},
\qquad
\mathrm{Mean\_S}(m)=\sum_i w_i y_i(m),
\qquad \sum_i w_i=1.
\label{eq:app-interactive-weights}
\end{equation}
The annotated state-evaluation sets are shared across methods.

\paragraph{Onset and Persistence under the Same Weights.}
Let $\mathcal{O}$ contain the 60 edit-onset items and $\mathcal{P}$ the 205 eligible post-onset items per method. These are evaluation items, not necessarily distinct image frames. Onset State Compliance and Temporal State Persistence preserve the weights of the overall state score:
\begin{equation}
S_{\mathrm{onset}}(m)=\frac{\sum_{i\in\mathcal{O}}w_i y_i(m)}{\sum_{i\in\mathcal{O}}w_i},
\qquad
S_{\mathrm{persist}}(m)=\frac{\sum_{i\in\mathcal{P}}w_i y_i(m)}{\sum_{i\in\mathcal{P}}w_i}.
\label{eq:app-interactive-phases}
\end{equation}
Writing $\alpha=\sum_{i\in\mathcal{O}}w_i$ gives the exact decomposition
\begin{equation}
\mathrm{Mean\_S}(m)=\alpha S_{\mathrm{onset}}(m)+(1-\alpha)S_{\mathrm{persist}}(m).
\label{eq:app-interactive-decomposition}
\end{equation}
For the frozen annotations, $\alpha\approx0.2811495$ and $1-\alpha\approx0.7188505$. Post-onset evaluation includes edits that failed at onset, so persistence is not conditioned on initial success. It measures retention across subsequent shot openings, rather than continuous frame-by-frame persistence within each video segment.

\begin{table}[!t]
\centering
\small
\setlength{\tabcolsep}{5pt}
\caption{\rev{Detailed six-component scores on shot-initial frames for the 32-case \benchlong~benchmark ($[0, 1]$, higher is better). Bold denotes the highest observed score in each column.}}
\label{tab:main-six}
\vspace{6pt}
\begin{tabular}{lcccccc}
\toprule
Method & Character $I$ & Scene $I$ & Object $I$ & Character $S$ & Scene $S$ & Object $S$ \\
\midrule
AniMaker & 0.2946 & 0.3829 & 0.4377 & 0.2678 & 0.3888 & 0.3667 \\
MovieAgent & \textbf{0.9692} & 0.4469 & 0.4516 & 0.3844 & 0.3681 & 0.3550 \\
ViMax & 0.9048 & 0.7752 & 0.6525 & 0.3812 & 0.4499 & 0.4451 \\
VideoMemory & 0.8993 & \textbf{0.9870} & 0.6361 & 0.2907 & 0.5001 & 0.3642 \\
\midrule
EvoMA (Base) & 0.8582 & 0.9844 & 0.8338 & 0.4912 & 0.7220 & 0.5733 \\
EvoMA (GRPO) & 0.8880 & 0.9800 & \textbf{0.8806} & \textbf{0.5705} & \textbf{0.7596} & \textbf{0.6880} \\
\bottomrule
\end{tabular}
\end{table}

\begin{table}[!t]
\centering
\small
\setlength{\tabcolsep}{5pt}
\caption{\rev{Reference-image six-component scores on the 32-case \benchlong~benchmark ($[0, 1]$, higher is better). Bold denotes the highest observed score in each column.}}
\label{tab:reference-six}
\vspace{6pt}
\begin{tabular}{lcccccc}
\toprule
Method & Character $I$ & Scene $I$ & Object $I$ & Character $S$ & Scene $S$ & Object $S$ \\
\midrule
VideoMemory & 0.8824 & 0.9941 & 0.4042 & 0.2900 & 0.4710 & 0.2076 \\
EvoMA (Base) & 0.8931 & 0.9577 & 0.7791 & 0.5829 & 0.6725 & 0.5567 \\
EvoMA (GRPO) & \textbf{0.9379} & \textbf{1.0000} & \textbf{0.8812} & \textbf{0.6523} & \textbf{0.7402} & \textbf{0.7295} \\
\bottomrule
\end{tabular}
\end{table}

\section{Detailed Quantitative Results}
\label{app:detailed-results}

\subsection{Six-Component Video Performance Breakdown}
Table~\ref{tab:main-six} provides the complete breakdown of all six component scores (Character $I$, Scene $I$, Object $I$, Character $S$, Scene $S$, Object $S$) \rev{evaluated on shot-initial frames for the 32-case \benchlong~benchmark (Appendix~\ref{app:first-frame-evaluation}). While several baselines preserve static appearance on individual identity axes (such as MovieAgent at 0.9692 Character $I$ and VideoMemory at 0.9870 Scene $I$), their state alignment drops sharply ($\le 0.3844$ Character $S$ and $\le 0.5001$ Scene $S$) as entities undergo scripted transitions. In contrast, EvoMA (GRPO) achieves the strongest state alignment across all three categories (0.5705 Character $S$, 0.7596 Scene $S$, and 0.6880 Object $S$) alongside the highest Object $I$ (0.8806) and competitive Character and Scene $I$.}

\subsection{Reference-Image Diagnostic Evaluation}
Table~\ref{tab:reference-six} reports conditioning-reference results \rev{on the 32-case \benchlong~benchmark }under the protocol in Appendix~\ref{app:reference-evaluation}, with the aggregation defined in Appendix~\ref{app:isa-aggregation}. The scores evaluate the actual entity reference images \rev{supplied} to the image generator. \rev{While VideoMemory maintains high character and scene identity (0.8824 and 0.9941), it struggles with object identity (0.4042) and dynamic state alignment across all categories ($\le 0.4710$). EvoMA (GRPO) achieves the highest score on all six components, consistently improving both identity consistency (0.9379 Character $I$, 1.0000 Scene $I$, and 0.8812 Object $I$) and state alignment (0.6523 Character $S$, 0.7402 Scene $S$, and 0.7295 Object $S$) over EvoMA (Base).}

\subsection{Performance by Story Length}
\label{app:per-case-performance}

Table~\ref{tab:isa-by-story-length} breaks down the \benchlong~comparison by story length. EvoMA (GRPO) achieves the highest mean first-frame ISA in every group: 0.8220 for 8 shots, 0.8072 for 12 shots, and 0.7414 for 16 shots. Its 16-shot score is 0.0806 below its 8-shot score, indicating some sensitivity to longer narratives while retaining the lead over the other systems. Similarly, on conditioning reference images, EvoMA (GRPO) achieves leading consistency across all story lengths (0.8385, 0.8467, and 0.7622 mean ISA for 8, 12, and 16 shots, respectively)\rev{, whereas AniMaker, MovieAgent, and ViMax are marked N/A because their architectures do not maintain or dynamically retrieve per-shot state reference images across the three entity categories.}

\begin{table}[!t]
\centering
\caption{\benchlong~performance by story length. ISA is measured on shot-initial frames and reference images ($[0, 1]$, higher is better). Scores are macro-averaged over cases within each group. Bold denotes the highest observed score in each column and group. \rev{Reference-image scores are reported for VideoMemory and EvoMA; the remaining baselines are marked N/A because their architectures do not retrieve per-shot state reference images across the three entity categories.}}
\label{tab:isa-by-story-length}
\vspace{6pt}
\small
\setlength{\tabcolsep}{2.5pt}
\begin{tabular}{lcccccccc}
\toprule
& \multicolumn{4}{c}{First Frame ISA} & \multicolumn{4}{c}{Reference Image ISA} \\
\cmidrule(lr){2-5} \cmidrule(lr){6-9}
Method & Character & Scene & Object & Mean & Character & Scene & Object & Mean \\
\midrule
\multicolumn{9}{l}{\textit{8 shots (8 cases)}} \\
AniMaker & 0.2645 & 0.4405 & 0.5002 & 0.4017 & N/A & N/A & N/A & N/A \\
MovieAgent & 0.6724 & 0.4211 & 0.5013 & 0.5316 & N/A & N/A & N/A & N/A \\
ViMax & 0.6830 & 0.5848 & 0.6414 & 0.6364 & N/A & N/A & N/A & N/A \\
VideoMemory & 0.6367 & 0.7589 & 0.5993 & 0.6650 & 0.6719 & 0.7227 & 0.4128 & 0.6024 \\
EvoMA (Base) & 0.6820 & 0.8914 & 0.7225 & 0.7653 & \textbf{0.8047} & 0.8438 & 0.7448 & 0.7977 \\
EvoMA (GRPO) & \textbf{0.7202} & \textbf{0.9018} & \textbf{0.8441} & \textbf{0.8220} & \textbf{0.8047} & \textbf{0.8594} & \textbf{0.8516} & \textbf{0.8385} \\
\midrule
\multicolumn{9}{l}{\textit{12 shots (16 cases)}} \\
AniMaker & 0.3454 & 0.3892 & 0.4345 & 0.3897 & N/A & N/A & N/A & N/A \\
MovieAgent & 0.7090 & 0.4220 & 0.4428 & 0.5246 & N/A & N/A & N/A & N/A \\
ViMax & 0.6652 & 0.6319 & 0.5536 & 0.6169 & N/A & N/A & N/A & N/A \\
VideoMemory & 0.6215 & 0.7302 & 0.4898 & 0.6138 & 0.6011 & 0.7786 & 0.2882 & 0.5560 \\
EvoMA (Base) & 0.7089 & 0.8302 & 0.7368 & 0.7586 & 0.7413 & 0.8255 & 0.6656 & 0.7441 \\
EvoMA (GRPO) & \textbf{0.7624} & \textbf{0.8576} & \textbf{0.8014} & \textbf{0.8072} & \textbf{0.8142} & \textbf{0.8984} & \textbf{0.8275} & \textbf{0.8467} \\
\midrule
\multicolumn{9}{l}{\textit{16 shots (8 cases)}} \\
AniMaker & 0.1696 & 0.3244 & 0.2397 & 0.2446 & N/A & N/A & N/A & N/A \\
MovieAgent & 0.6166 & 0.3648 & 0.2261 & 0.4025 & N/A & N/A & N/A & N/A \\
ViMax & 0.5586 & 0.6014 & 0.4468 & 0.5356 & N/A & N/A & N/A & N/A \\
VideoMemory & 0.5004 & 0.7548 & 0.4215 & 0.5589 & 0.4707 & 0.6504 & 0.2344 & 0.4518 \\
EvoMA (Base) & 0.5989 & 0.8610 & 0.6181 & 0.6927 & 0.6647 & 0.7656 & 0.5957 & 0.6753 \\
EvoMA (GRPO) & \textbf{0.6720} & \textbf{0.8622} & \textbf{0.6901} & \textbf{0.7414} & \textbf{0.7474} & \textbf{0.8242} & \textbf{0.7148} & \textbf{0.7622} \\
\bottomrule
\end{tabular}
\end{table}

\subsection{Interactive Generation Results}
\label{app:interactive-results}

Table~\ref{tab:interactive-full} reports ISA and identity consistency on the 20-case \benchinter~suite under the protocol in Appendix~\ref{app:interactive-evaluation}. Identity is evaluated on the same generated shot-initial frames used for the state, onset, and persistence results in Table~\ref{tab:interactive-isa}.

\begin{table}[!t]
\centering
\caption{Detailed interactive performance on \benchinter. We report Identity Consistency ($I$) and \rev{Identity--State Alignment (ISA)} on shot-initial frames ($[0, 1]$, higher is better). Bold denotes the highest observed score in each column.}
\label{tab:interactive-full}
\label{tab:interactive-isa-full}
\label{tab:interactive-identity}
\vspace{6pt}
\small
\setlength{\tabcolsep}{3.5pt}
\begin{tabular}{lcccccccc}
\toprule
& \multicolumn{4}{c}{Identity Consistency ($I$)} & \multicolumn{4}{c}{\rev{Identity--State Alignment (ISA)}} \\
\cmidrule(lr){2-5} \cmidrule(lr){6-9}
Method & Character & Scene & Object & Mean & Character & Scene & Object & Mean \\
\midrule
LongLive 1.0 & \textbf{0.9617} & 0.9667 & 0.7037 & 0.8773 & 0.5562 & 0.5042 & 0.3962 & 0.4855 \\
AniMaker & 0.6768 & 0.8444 & 0.5535 & 0.6916 & 0.5132 & 0.7488 & 0.5531 & 0.6050 \\
MovieAgent & 0.9000 & 0.2833 & 0.2043 & 0.4626 & 0.5470 & 0.4128 & 0.3092 & 0.4230 \\
ViMax & 0.8167 & 0.9333 & 0.3858 & 0.7120 & 0.5100 & 0.6714 & 0.4262 & 0.5358 \\
\midrule
EvoMA (Base) & 0.9400 & \textbf{0.9778} & \textbf{0.8780} & \textbf{0.9319} & \textbf{0.9482} & \textbf{0.9530} & 0.8666 & \textbf{0.9226} \\
EvoMA (GRPO) & 0.9341 & 0.9389 & 0.8635 & 0.9122 & 0.9415 & 0.9403 & \textbf{0.8686} & 0.9168 \\
\bottomrule
\end{tabular}
\vspace{-8pt}
\end{table}

\rev{Both EvoMA (Base) and EvoMA (GRPO) exceed 0.91 across Mean $I$ (0.9319 and 0.9122), Mean $S$ (0.9133 and 0.9214; Table~\ref{tab:interactive-isa}), and Mean ISA (0.9226 and 0.9168), substantially outperforming all external baselines ($\le 0.6050$ Mean ISA). Moreover, policy optimization in EvoMA (GRPO) markedly improves immediate edit realization at arrival boundaries, raising onset compliance $S_{\mathrm{onset}}$ from 0.8617 to 0.9238 while maintaining high temporal persistence ($S_{\mathrm{persist}} = 0.9205$). By contrast, LongLive 1.0 attains the highest Character $I$ (0.9617) but only 0.0937 Mean $S$, illustrating that strong identity preservation alone does not establish faithful user-edit realization.}

\subsection{ST-Bench Evaluation Protocol and Setup}
\label{app:stbench-details}
To evaluate out-of-distribution generalization beyond \benchname, we benchmark EvoMA on ST-Bench~\citep{zhang2025storymem}, comprising 30 multi-shot narrative stories (300 video prompts).

\paragraph{Pipeline Configuration.}
We maintain the identical core pipeline as our main narrative experiment: Gemini-3.6-Flash for high-level global planning, GPT Image 2.5 Flare for keyframe reference rendering, Qwen3-VL-8B with our trained LoRA adapters for the memory writing policy ($\pi_\theta^{\mathrm{write}}$, rollout step 50) and state retrieval policy ($\pi_\phi^{\mathrm{ret}}$, rollout step 25), and base model verification for multimodal grounded verification. The video synthesis backend is adapted to Wan2.2 ($832\times464$, 30 FPS). 

\paragraph{Evaluation Metrics and Limitations.}
Following the official ST-Bench protocol~\citep{zhang2025storymem}, evaluation uses LAION aesthetic predictor~\citep{huang2024vbench} for visual aesthetic quality, and ViCLIP for prompt following and cross-shot consistency (Table~\ref{tab:stbench}). While EvoMA leads on four of five metrics (with unconstrained Wan2.2-T2V slightly higher on single-shot prompt following), these embedding-based similarity metrics primarily measure superficial visual resemblance and text matching. In stories where characters and environments remain largely static, high feature similarity rewards unchanging visual appearance rather than active memory dynamics. They fail to test whether an agent correctly detects mutations (e.g., costume changes, progressive damage, entity transfers), updates memory, and suppresses obsolete past states, underscoring the critical necessity of \benchname~for rigorous dynamic state evaluation.

\revstart\subsection{Five-Frame Evaluation on \benchlong}
\label{app:five-frame-evaluation}

Our method focuses on memory writing and retrieval for reference-conditioned video generation, where the primary shot-initial evaluation directly measures whether each shot begins with the intended entity identity and state. To examine whether our main comparative findings extend beyond shot openings to full video clips, we additionally evaluate five uniformly sampled frames per clip for all six methods on the 32-case \benchlong~benchmark (384 clips per method). This complementary evaluation captures the combined effects of memory-conditioned generation, the video generator's temporal behavior, and target visibility across the clip.

\paragraph{Evaluation Protocol.}
For a clip with $N$ decoded frames, we sample five frames at indices $\operatorname{round}((N-1)q)$ for $q\in\{0,0.25,0.5,0.75,1\}$ and supply them chronologically as $F_1,\ldots,F_5$ to the frozen Qwen3.7-Plus judge ($T=0$).
For Identity Consistency ($I$), the judge compares $F_1,\ldots,F_5$ against the entity's within-video anchor $A$ (Appendix~\ref{app:first-frame-evaluation}) and returns a separate binary judgment for each frame based on current-frame visual evidence; the clip score is the mean across all five frames.
For State Alignment ($S$), to distinguish attributes that should remain invariant from those that should evolve within a shot, we replace the single opening state description with two script-derived requirement lists: {\small\fontencoding{T1}\fontfamily{lmtt}\selectfont STATE\_TO\_MAINTAIN} specifies persistent attributes that must remain consistent across all assessable views, while {\small\fontencoding{T1}\fontfamily{lmtt}\selectfont STATE\_CHANGES} specifies within-clip transitions through their starting and resulting conditions. Natural pose, action, and camera viewpoint changes (such as pans or close-ups revealing regions at different times) are accommodated without being treated as state errors. Given $F_1,\ldots,F_5$ and both lists, the judge returns a single binary verdict for the clip, scoring $1$ only when all maintenance and transition requirements are visually supported in temporal order without contradiction or unexplained reversion, and $0$ otherwise.
We aggregate the clip identity and state scores across entities, shots, and stories to compute category and mean ISA following Appendix~\ref{app:isa-aggregation}.

\begin{table}[!t]\revstart
\centering
\small
\setlength{\tabcolsep}{5pt}
\caption{Five-frame component scores on \benchlong~($[0,1]$, higher is better). Bold denotes the highest observed score in each column.}
\label{tab:five-frame-six}
\vspace{6pt}
\begin{tabular}{lcccccc}
\toprule
Method & Character $I$ & Scene $I$ & Object $I$ & Character $S$ & Scene $S$ & Object $S$ \\
\midrule
AniMaker & 0.3855 & 0.5973 & 0.5609 & 0.3298 & 0.5167 & 0.5005 \\
MovieAgent & \textbf{0.9023} & 0.6189 & 0.5303 & 0.4577 & 0.4003 & 0.4229 \\
ViMax & 0.8577 & 0.8720 & 0.7253 & 0.4059 & 0.5438 & 0.4790 \\
VideoMemory & 0.7064 & 0.9345 & 0.6099 & 0.3443 & 0.5202 & 0.4037 \\
\midrule
EvoMA (Base) & 0.7984 & 0.9777 & 0.8572 & 0.5230 & 0.6957 & 0.6227 \\
EvoMA (GRPO) & 0.8328 & \textbf{0.9900} & \textbf{0.8719} & \textbf{0.5727} & \textbf{0.7493} & \textbf{0.6825} \\
\bottomrule
\end{tabular}
\end{table}

\begin{table}[!t]\revstart
\centering
\small
\setlength{\tabcolsep}{8pt}
\caption{Five-frame category and mean ISA on \benchlong~($[0,1]$, higher is better). Bold denotes the highest observed score in each column.}
\label{tab:five-frame-isa}
\vspace{6pt}
\begin{tabular}{lcccc}
\toprule
Method & Character ISA & Scene ISA & Object ISA & Mean ISA \\
\midrule
AniMaker & 0.3577 & 0.5570 & 0.5307 & 0.4818 \\
MovieAgent & 0.6800 & 0.5096 & 0.4766 & 0.5554 \\
ViMax & 0.6318 & 0.7079 & 0.6022 & 0.6473 \\
VideoMemory & 0.5253 & 0.7274 & 0.5068 & 0.5865 \\
\midrule
EvoMA (Base) & 0.6607 & 0.8367 & 0.7400 & 0.7458 \\
EvoMA (GRPO) & \textbf{0.7028} & \textbf{0.8696} & \textbf{0.7772} & \textbf{0.7832} \\
\bottomrule
\end{tabular}
\end{table}

\paragraph{Results.}
Tables~\ref{tab:five-frame-six} and~\ref{tab:five-frame-isa} report the component scores and ISA across the sampled clips. EvoMA (GRPO) achieves the highest ISA in all three entity categories and overall, reaching a mean ISA of 0.7832 compared with 0.7458 for EvoMA (Base) and 0.6473 for the strongest external baseline, ViMax. Consistent with our primary evaluation, Table~\ref{tab:five-frame-six} shows that the largest gains come from dynamic state alignment ($S$), where EvoMA (GRPO) leads across Character (0.5727), Scene (0.7493), and Object (0.6825) while preserving strong identity consistency throughout the generated clips.

\revstop\section{Interactive Streaming Protocol and Runtime Audit}
\label{app:interactive-protocol}

Let user edit $e$ specify an effective 0-based arrival shot boundary $b(e) \in \{0, \dots, T-1\}$. At shot index $t$, the set of newly arriving user edits is $\mathcal{U}_t^{\mathrm{new}} = \{e : b(e) = t\}$, and the accumulated historical edit context is $\mathcal{U}_t^{\mathrm{hist}} = \{e : b(e) \le t\}$. Generation proceeds under strict online causality governed by five operational rules:

\textbf{\emph{Causal Horizon and Future Masking.} } For shot $t$, generation observes only current instruction $x_t$, newly revealed edits $\mathcal{U}_t^{\mathrm{new}}$, frozen initial reference assets $\mathcal{R}_0$ (per method interface), and causally produced historical outputs $y_{<t}$. Future narrative shots $x_{>t}$, future edits $\mathcal{U}_{>t}^{\mathrm{new}}$, and future video frames remain strictly masked.

\textbf{\emph{Strict Onset Boundary.} } The arrival boundary $b(e)$ is 0-based. An edit must take effect on the very first decoded frame of shot $b(e)$, without accommodation delays or warmup grace periods.

\textbf{\emph{Boundary-Only Revelation.} } A user edit is revealed strictly at boundary $b(e)$ as an incremental directive. Adapters do not broadcast active edit ledgers or text summaries to subsequent shots.

\textbf{\emph{History Immutability.} } Previously generated video clips $y_{<t}$ are strictly immutable; retroactive re-rendering, editing, or rollback is prohibited.

\textbf{\emph{Accumulation and Superseding.} } Unrelated edits accumulate concurrently. When a subsequent edit targets the same entity attribute (e.g., Case 17 luggage, Case 18 weather, Case 19 tool, Case 20 water level, all arriving at shot index 8), the new requirement supersedes and terminates the prior requirement for that attribute.

\paragraph{\rev{Baseline Adaptation and Runtime Audit.}}
\rev{We audit the runtime inputs of the interactive baseline adapters (AniMaker, MovieAgent, ViMax, and LongLive 1.0) against the causal interface above, verifying that future narrative shots ($x_{>t}$), future user edits ($\mathcal{U}_{>t}^{\mathrm{new}}$), and future video frames ($y_{>t}$) remain strictly masked at each shot boundary. VideoMemory~\citep{zhou2026videomemory} is excluded because constructing its initial memory bank requires full-storyboard global planning: its memory agent consumes the complete storyboard to pre-plan assets across all shots before video generation. Replacing this offline planning stage with online incremental memory updates would materially alter the original method rather than serve as a standard interface adaptation under the causal streaming protocol.}

Interactive identity, edit-compliance, and persistence evaluation follows Appendix~\ref{app:interactive-evaluation}. Additional identity and ISA results are reported in Appendix~\ref{app:interactive-results}.

\section{Ablation Details and Memory Dynamics}
\label{app:ablation-details}
\rev{The standardized ablation subset is a length-stratified sample of \benchlong~(Table~\ref{tab:longvideo-inventory}) comprising 8 cases across two 8-shot cases (Cases 1 and 7), four 12-shot cases (Cases 9, 10, 13, and 21), and two 16-shot cases (Cases 30 and 32), preserving the exact $1:2:1$ story-length ratio of the full 32-case benchmark (96 total shots, 388 annotated entity--shot records).}

\subsection{Component Ablation Studies}
\label{app:component-ablations}
Table~\ref{tab:ablation-isa} presents ISA evaluations on shot-initial frames alongside reference images.

\begin{table}[!t]
\centering
\caption{Ablation results on \benchlong. We report ISA on shot-initial frames and reference images ($[0, 1]$, higher is better).}
\label{tab:ablation-isa}
\vspace{6pt}
\small
\setlength{\tabcolsep}{2.5pt}
\begin{tabular}{lcccccccc}
\toprule
& \multicolumn{4}{c}{First Frame ISA} & \multicolumn{4}{c}{Reference Image ISA} \\
\cmidrule(lr){2-5} \cmidrule(lr){6-9}
Ablation Setting & Character & Scene & Object & Mean & Character & Scene & Object & Mean \\
\midrule
\multicolumn{9}{l}{\textit{Decoupled Policy Optimization (Section~\ref{sec:rl})}} \\
EvoMA (Base) & 0.6962 & 0.8591 & 0.7296 & 0.7616 & 0.8249 & 0.7839 & 0.7148 & 0.7745 \\
+ Writing policy ($\pi_\theta^{\mathrm{write}}$ only) & 0.6783 & \textbf{0.8944} & 0.7512 & 0.7746 & 0.7522 & 0.8112 & 0.7207 & 0.7614 \\
+ Retrieval policy ($\pi_\phi^{\mathrm{ret}}$ only) & 0.7044 & 0.8455 & 0.7714 & 0.7738 & 0.7867 & 0.8307 & 0.8353 & 0.8176 \\
Full EvoMA (GRPO) & \textbf{0.7568} & 0.8872 & \textbf{0.8089} & \textbf{0.8176} & \textbf{0.8566} & \textbf{0.8451} & \textbf{0.8783} & \textbf{0.8600} \\
\midrule
\multicolumn{9}{l}{\textit{Training Paradigm}} \\
EvoMA (SFT) & 0.6945 & 0.8473 & 0.7505 & 0.7641 & 0.7901 & 0.7135 & 0.7682 & 0.7573 \\
\midrule
\multicolumn{9}{l}{\textit{Multimodal Verification Layer (Section~\ref{sec:loop})}} \\
Base w/o Verification & 0.7100 & 0.8261 & 0.7144 & 0.7502 & 0.8379 & 0.7813 & 0.8125 & 0.8105 \\
GRPO w/o Verification & 0.7615 & 0.8239 & 0.7603 & 0.7819 & 0.8394 & 0.8008 & 0.8288 & 0.8230 \\
\midrule
\multicolumn{9}{l}{\textit{Global Planner Generalization}} \\
Global Qwen + Base & 0.6744 & 0.8045 & 0.7091 & 0.7293 & 0.7331 & 0.7539 & 0.7383 & 0.7418 \\
Global Qwen + GRPO & 0.7541 & 0.8773 & 0.8085 & 0.8133 & 0.8108 & 0.8359 & 0.9342 & 0.8603 \\
\bottomrule
\end{tabular}
\vspace{-8pt}
\end{table}

\paragraph{Decoupled Policy Optimization.}
We assess the individual and joint contributions of the writing ($\pi_\theta^{\mathrm{write}}$) and retrieval ($\pi_\phi^{\mathrm{ret}}$) policies. As shown in Table~\ref{tab:ablation-isa}, sequentially optimizing both policies substantially outperforms optimizing either policy in isolation (0.8176 vs.\ 0.7746 and 0.7738 ISA on shot-initial frames). Optimizing the writer alone drops reference image quality when the unoptimized retriever fails to fetch updated states, while optimizing the retriever alone cannot accommodate novel mutations.

\paragraph{Training Paradigm.}
We compare GRPO with two-level credit assignment against supervised fine-tuning (SFT) on teacher trajectories. \rev{EvoMA (SFT) yields negligible gains over the base model on shot-initial frames (0.7641 vs.\ 0.7616 ISA) and degrades reference-image ISA (0.7573 vs.\ 0.7745). While the base model tends to propose more candidate writes, the stronger teacher model makes selective, high-precision updates; fitting the teacher's distribution via SFT makes the student overly conservative (80 proposals and 85 final states vs.\ 116 proposals and 95 final states for Base in Table~\ref{tab:memory-counts}). With our verification layer filtering or correcting erroneous proposals at test time, moderate over-proposing (as in Base) remains recoverable, whereas omitting true state transitions (as in SFT) permanently deprives downstream retrieval of updated states. By optimizing the policy directly on trajectories sampled from the student model itself rather than imitating the teacher's distribution, GRPO avoids this conservative bias and achieves 0.8176 first-frame ISA and 0.8600 reference ISA.}

\paragraph{Multimodal Verification Layer.}
Disabling verification allows spurious mutations to accumulate in memory (Table~\ref{tab:memory-counts}), consistently degrading downstream video consistency for both Base and GRPO (Table~\ref{tab:ablation-isa}). While unverified Base admits unconstrained proposals that superficially elevate reference-image matching, this gain fails in video generation. For full EvoMA (GRPO), verification protects both reference conditioning and downstream video fidelity.

\paragraph{Global Planner Generalization.}
We test whether EvoMA's learned memory policies generalize across different narrative planning backbones by replacing Gemini-3.6-Flash with open-source Qwen3-VL-8B. GRPO achieves a consistent +0.0840 ISA gain on shot-initial frames, confirming that our memory policy optimization is robust to the choice of global LLM.

\begin{table}[!t]
\centering
\caption{Detailed six-component scores on the matched 8-case video ablation subset.}
\label{tab:ablation-six}
\vspace{6pt}
\small
\setlength{\tabcolsep}{4.5pt}
\begin{tabular}{lcccccc}
\toprule
& \multicolumn{3}{c}{Identity Consistency ($I$)} & \multicolumn{3}{c}{State Alignment ($S$)} \\
\cmidrule(lr){2-4} \cmidrule(lr){5-7}
Ablation Setting & Character & Scene & Object & Character & Scene & Object \\
\midrule
\multicolumn{7}{l}{\textit{Decoupled Policy Optimization (Section~\ref{sec:rl})}} \\
EvoMA (Base) & 0.9094 & \textbf{1.0000} & 0.8485 & 0.4829 & 0.7181 & 0.6108 \\
+ Writing policy ($\pi_\theta^{\mathrm{write}}$ only) & 0.9110 & \textbf{1.0000} & 0.8378 & 0.4456 & \textbf{0.7889} & 0.6646 \\
+ Retrieval policy ($\pi_\phi^{\mathrm{ret}}$ only) & 0.9147 & \textbf{1.0000} & 0.8787 & 0.4940 & 0.6911 & 0.6640 \\
Full EvoMA (GRPO) & \textbf{0.9435} & 0.9896 & \textbf{0.8936} & \textbf{0.5701} & 0.7849 & \textbf{0.7241} \\
\midrule
\multicolumn{7}{l}{\textit{Training Paradigm}} \\
EvoMA (SFT) & 0.9116 & 1.0000 & 0.8683 & 0.4773 & 0.6945 & 0.6327 \\
\midrule
\multicolumn{7}{l}{\textit{Multimodal Verification Layer (Section~\ref{sec:loop})}} \\
Base w/o Verification & 0.8945 & 1.0000 & 0.8309 & 0.5256 & 0.6522 & 0.5980 \\
GRPO w/o Verification & 0.9332 & 1.0000 & 0.8204 & 0.5898 & 0.6478 & 0.7002 \\
\midrule
\multicolumn{7}{l}{\textit{Global Planner Generalization}} \\
Global Qwen + Base & 0.9304 & 1.0000 & 0.8214 & 0.4184 & 0.6089 & 0.5967 \\
Global Qwen + GRPO & 0.9416 & 1.0000 & 0.9013 & 0.5666 & 0.7545 & 0.7157 \\
\bottomrule
\end{tabular}
\vspace{-8pt}
\end{table}

\begin{table}[!t]
\centering
\caption{Detailed six-component reference-image scores on the matched 8-case ablation subset.}
\label{tab:ablation-reference-six}
\vspace{6pt}
\small
\setlength{\tabcolsep}{4.5pt}
\begin{tabular}{lcccccc}
\toprule
& \multicolumn{3}{c}{Identity Consistency ($I$)} & \multicolumn{3}{c}{State Alignment ($S$)} \\
\cmidrule(lr){2-4} \cmidrule(lr){5-7}
Ablation Setting & Character & Scene & Object & Character & Scene & Object \\
\midrule
\multicolumn{7}{l}{\textit{Decoupled Policy Optimization (Section~\ref{sec:rl})}} \\
EvoMA (Base) & 0.9401 & 0.9583 & 0.8164 & 0.7096 & 0.6094 & 0.6133 \\
+ Writing policy ($\pi_\theta^{\mathrm{write}}$ only) & 0.9253 & 0.9896 & 0.7500 & 0.5790 & 0.6328 & 0.6914 \\
+ Retrieval policy ($\pi_\phi^{\mathrm{ret}}$ only) & 0.9484 & 1.0000 & 0.9049 & 0.6250 & 0.6615 & 0.7656 \\
Full EvoMA (GRPO) & \textbf{0.9518} & \textbf{1.0000} & \textbf{0.9401} & \textbf{0.7613} & \textbf{0.6901} & \textbf{0.8164} \\
\midrule
\multicolumn{7}{l}{\textit{Training Paradigm}} \\
EvoMA (SFT) & 0.9557 & 0.9896 & 0.8242 & 0.6246 & 0.4375 & 0.7122 \\
\midrule
\multicolumn{7}{l}{\textit{Multimodal Verification Layer (Section~\ref{sec:loop})}} \\
Base w/o Verification & 0.9336 & 0.9896 & 0.8581 & 0.7422 & 0.5729 & 0.7669 \\
GRPO w/o Verification & 0.9484 & 0.9896 & 0.8776 & 0.7305 & 0.6120 & 0.7799 \\
\midrule
\multicolumn{7}{l}{\textit{Global Planner Generalization}} \\
Global Qwen + Base & 0.9332 & 0.9714 & 0.8008 & 0.5330 & 0.5365 & 0.6758 \\
Global Qwen + GRPO & 0.9327 & 1.0000 & 0.9596 & 0.6888 & 0.6719 & 0.9089 \\
\bottomrule
\end{tabular}
\vspace{-8pt}
\end{table}

\subsection{Detailed Six-Component Ablation Breakdown}
\label{app:six-component-ablation}
Table~\ref{tab:ablation-six} and Table~\ref{tab:ablation-reference-six} present the complete six-component breakdowns for shot-initial video frames and conditioning reference images, respectively. Across both evaluations, scene identity remains near ceiling across all configurations, whereas policy optimization predominantly improves dynamic state alignment ($S$). In particular, full EvoMA (GRPO) achieves marked gains in character state alignment ($0.5701$ vs.\ $0.4829$ on video, $0.7613$ vs.\ $0.7096$ on references) and object state alignment ($0.7241$ vs.\ $0.6108$ on video, $0.8164$ vs.\ $0.6133$ on references) over Base. Furthermore, optimizing either policy in isolation yields suboptimal state alignment on complementary axes (e.g., character state on video drops to $0.4456$ under writer-only optimization). These results support sequentially optimizing both policies rather than optimizing either policy alone on the evaluated subset.

\begin{table}[!t]
\centering
\caption{Operational memory execution statistics across the matched 8-case subset (96 shots). \rev{Proposed counts candidate memory writes;} \rev{Verified counts writes approved and committed after verification (without verification, executable proposals are committed directly);} \rev{Final denotes total registered entity-state versions (including initial states);} Exact Dups counts identical within-entity descriptions; Coverage denotes the fraction of the 388 required entity-shot pairs supplied with at least one attributable reference. Counts are pooled across cases and differ from macro-averaged ISA.}
\label{tab:memory-counts}
\vspace{6pt}
\small
\setlength{\tabcolsep}{6pt}
\begin{tabular}{lccccc}
\toprule
Ablation Setting & Proposed & \rev{Verified} & Final & Exact Dups & Coverage \\
\midrule
\multicolumn{6}{l}{\textit{Decoupled Policy Optimization (Section~\ref{sec:rl})}} \\
EvoMA (Base) & 116 & \rev{63} & 95 & 0 & 86.1\% \\
+ Writing policy ($\pi_\theta^{\mathrm{write}}$ only) & 87 & \rev{70} & 102 & 0 & 84.8\% \\
+ Retrieval policy ($\pi_\phi^{\mathrm{ret}}$ only) & 108 & \rev{67} & 99 & 0 & 91.0\% \\
Full EvoMA (GRPO) & 87 & \rev{76} & 109 & 0 & \textbf{94.8\%} \\
\midrule
\multicolumn{6}{l}{\textit{Training Paradigm}} \\
EvoMA (SFT) & 80 & \rev{53} & 85 & 0 & 88.7\% \\
\midrule
\multicolumn{6}{l}{\textit{Multimodal Verification Layer (Section~\ref{sec:loop})}} \\
Base w/o Verification & 100 & \rev{95} & 128 & 18 & 89.2\% \\
GRPO w/o Verification & 79 & \rev{79} & 111 & 8 & 89.9\% \\
\midrule
\multicolumn{6}{l}{\textit{Global Planner Generalization}} \\
Global Qwen + Base & 133 & \rev{75} & 108 & 0 & 88.1\% \\
Global Qwen + GRPO & 93 & \rev{73} & 106 & 0 & 94.3\% \\
\bottomrule
\end{tabular}
\vspace{-8pt}
\end{table}

\subsection{Memory Operation Dynamics and Redundancy Audit}
\label{app:memory-dynamics}
Table~\ref{tab:memory-counts} reports operational memory execution statistics across the matched 8-case subset (96 shots).
\nopagebreak[4]

\rev{As shown in Table~\ref{tab:memory-counts}, Base proposes many candidate writes (116 proposed), while the verifier intercepts erroneous or redundant proposals to commit 63 verified updates (95 final states). In contrast, SFT fits the teacher's selective write frequency without matching its precision, reducing proposals to 80 (53 verified updates) and retaining only 85 final states. Full EvoMA (GRPO) makes 87 targeted proposals with high precision (76 verified updates), yielding the most complete state catalog (109 final states) and the highest required-reference coverage (94.8\% vs.\ 88.7\% for SFT and 86.1\% for Base). Moreover, disabling verification allows redundant states to accumulate (18 and 8 exact duplicates for Base and GRPO, respectively), whereas our verification layer eliminates exact duplicates (0 across all verified settings) while safeguarding downstream reference quality.}

\revstart\subsection{Qualitative Policy and Planner Ablations}
\label{app:qualitative-ablation}

\begin{figure}[!t]\revstart
\centering
{\revstop\includegraphics[width=\textwidth]{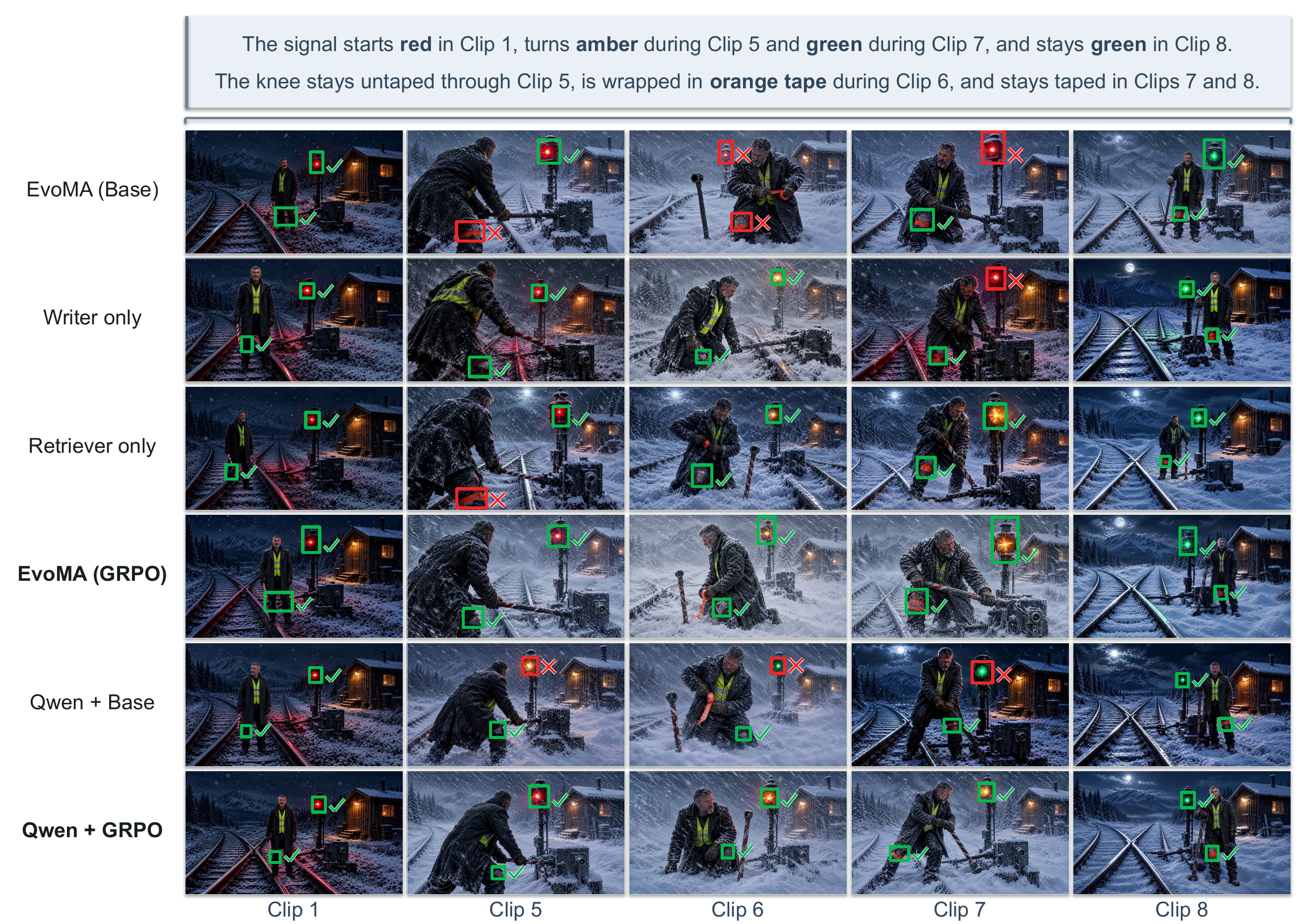}}
\caption{\textbf{Qualitative policy and planner ablations on \benchlong{}.} We visualize shot-initial frames across Clips 1, 5, 6, 7, and 8, where green ($\checkmark$) and red ($\times$) denote compliance and violation in tracking concurrent entity mutations (railway signal progression and character knee tape). While single-policy ablations and unoptimized backbones suffer from premature transitions or state reversion, full EvoMA (GRPO) accurately coordinates all state changes across both Gemini-3.6-Flash and Qwen3-VL-8B planners.}
\label{fig:app-ablation-case001}
\end{figure}

Figure~\ref{fig:app-ablation-case001} qualitatively corroborates the ablation findings in Table~\ref{tab:ablation-isa} by comparing state transition timing across policy configurations (under the default Gemini-3.6-Flash planner in the top four rows and the alternative Qwen3-VL-8B planner in the bottom two rows). In this narrative, the railway signal is scripted to shift from red to amber during Clip~5 and to green during Clip~7 (requiring amber at the openings of Clips~6 and~7, and green at Clip~8), while the character wraps his knee in orange tape during Clip~6 (requiring an untaped knee through Clip~5 and orange tape at the openings of Clips~7 and~8).

Examining decoupled policy optimization reveals how writing and retrieval errors manifest visually. EvoMA (Base) hallucinates the orange knee tape prematurely at Clip~5 (prior to the scripted wrapping in Clip~6) and fails to update the signal light, retaining a stale red state across Clips~6 and~7. Optimizing the writing policy alone successfully commits the red-to-amber transition for Clip~6, but without an optimized retriever, the model reverts to the outdated red state at Clip~7. Conversely, optimizing the retrieval policy alone sustains the amber signal across Clips~6 and~7, yet still exhibits premature knee taping at Clip~5 due to uncalibrated upstream state writing. Sequentially optimizing both policies in EvoMA (GRPO) resolves these complementary failure modes, aligning the onset and persistence of both entity trajectories across all shots. Finally, when paired with the Qwen3-VL-8B global planner, \emph{Qwen + Base} prematurely advances the signal progression (rendering amber at Clip~5 and green at Clips~6 and~7), whereas \emph{Qwen + GRPO} faithfully preserves the intended transition schedule, confirming that our learned memory policies generalize effectively across planning backbones.

\revstop\begin{table}[!t]
\centering
\caption{Cross-backbone policy generalization on \benchlong{} (8-case matched subset). We evaluate original instruction-model base policies against GRPO-optimized checkpoints for both memory writing and retrieval ($[0, 1]$, higher is better).}
\label{tab:cross-backbone-isa}
\vspace{6pt}
\small
\setlength{\tabcolsep}{2.5pt}
\begin{tabular}{lcccccccc}
\toprule
& \multicolumn{4}{c}{First Frame ISA} & \multicolumn{4}{c}{Reference Image ISA} \\
\cmidrule(lr){2-5} \cmidrule(lr){6-9}
Ablation Setting & Character & Scene & Object & Mean & Character & Scene & Object & Mean \\
\midrule
\multicolumn{9}{l}{\textit{Qwen3-VL-4B Backbone}} \\
Base & 0.6429 & 0.8388 & 0.7341 & 0.7386 & 0.7461 & 0.7630 & 0.6888 & 0.7326 \\
Full EvoMA (GRPO) & \textbf{0.7061} & \textbf{0.8549} & \textbf{0.7526} & \textbf{0.7712} & \textbf{0.8171} & \textbf{0.8451} & \textbf{0.7513} & \textbf{0.8045} \\
\midrule
\multicolumn{9}{l}{\textit{InternVL3.5-8B Backbone}} \\
Base & 0.6656 & 0.7568 & 0.6720 & 0.6981 & 0.7181 & 0.5885 & 0.4219 & 0.5762 \\
Full EvoMA (GRPO) & \textbf{0.6991} & \textbf{0.8203} & \textbf{0.7604} & \textbf{0.7599} & \textbf{0.7806} & \textbf{0.8229} & \textbf{0.7318} & \textbf{0.7784} \\
\bottomrule
\end{tabular}
\vspace{-8pt}
\end{table}

\subsection{Cross-Backbone Training Exploration}
\label{app:cross-backbone}
To evaluate whether our decoupled reinforcement learning formulation generalizes across multimodal model architectures and parameter scales, we train and evaluate EvoMA policies over two alternative vision-language backbones: compact \textbf{Qwen3-VL-4B}~\citep{bai2025qwen3} and architecture-distinct \textbf{InternVL3.5-8B}~\citep{wang2025internvl3}. For each backbone family, we evaluate the original instruction base model against GRPO-optimized checkpoints for both memory writing and reference retrieval under the shared generation pipeline.

As shown in Table~\ref{tab:cross-backbone-isa}, GRPO consistently elevates end-to-end generation quality across both model families. On Qwen3-VL-4B, GRPO improves mean shot-initial-frame ISA from 0.7386 to 0.7712 and reference-image ISA from 0.7326 to 0.8045. On InternVL3.5-8B, GRPO improves shot-initial-frame ISA from 0.6981 to 0.7599 and substantially boosts reference-image ISA from 0.5762 to 0.7784 (+0.2022). These paired gains demonstrate that our decoupled policy optimization framework transfers effectively across varying parameter scales and model architectures.

\section{\rev{User Study Protocol}}
\label{app:user-study}

\subsection{Viewing Interface and Rating Task}
The interface defaults to side-by-side shot-initial frames, with synchronized shot navigation for A and B. Participants may switch to the full videos; the interface recommends video viewing but permits frame-only evaluation. Script-derived expected states are displayed below the frames, and participants can consult a state-change summary or the complete script. The guidance emphasizes whether a changed state persists until the script specifies a subsequent change, while also considering persistent entity identity. These annotations describe intended states, not automated judgments of the generated images.

For each pair, participants separately rate character, scene, object, and overall consistency. The category-specific questions concern both entity identity and script-consistent visual states. Overall consistency is an independent holistic judgment, not an average of the other three ratings. Each question permits four responses: A is better, B is better, comparable (tie), or unable to judge. Thus, the task is not a forced binary choice.

\subsection{Win-Rate Definition}
For method $m$ and rating dimension $d$, let $W_{m,d}$, $L_{m,d}$, and $T_{m,d}$ denote wins, losses, and ties after mapping the anonymous A/B responses to method identities. We compute
\begin{equation}
\operatorname{WinRate}_{m,d}
= \frac{W_{m,d}}{W_{m,d}+L_{m,d}+T_{m,d}}\times 100\%.
\label{eq:user-study-win-rate}
\end{equation}
\rev{Ties remain in the denominator but do not count as wins; unable-to-judge responses are excluded from the denominator.} Each comparison contributes one outcome to each of its two methods in each dimension.

\revstart\begin{figure}[!t]\revstart
\centering
{\revstop\includegraphics[width=\textwidth]{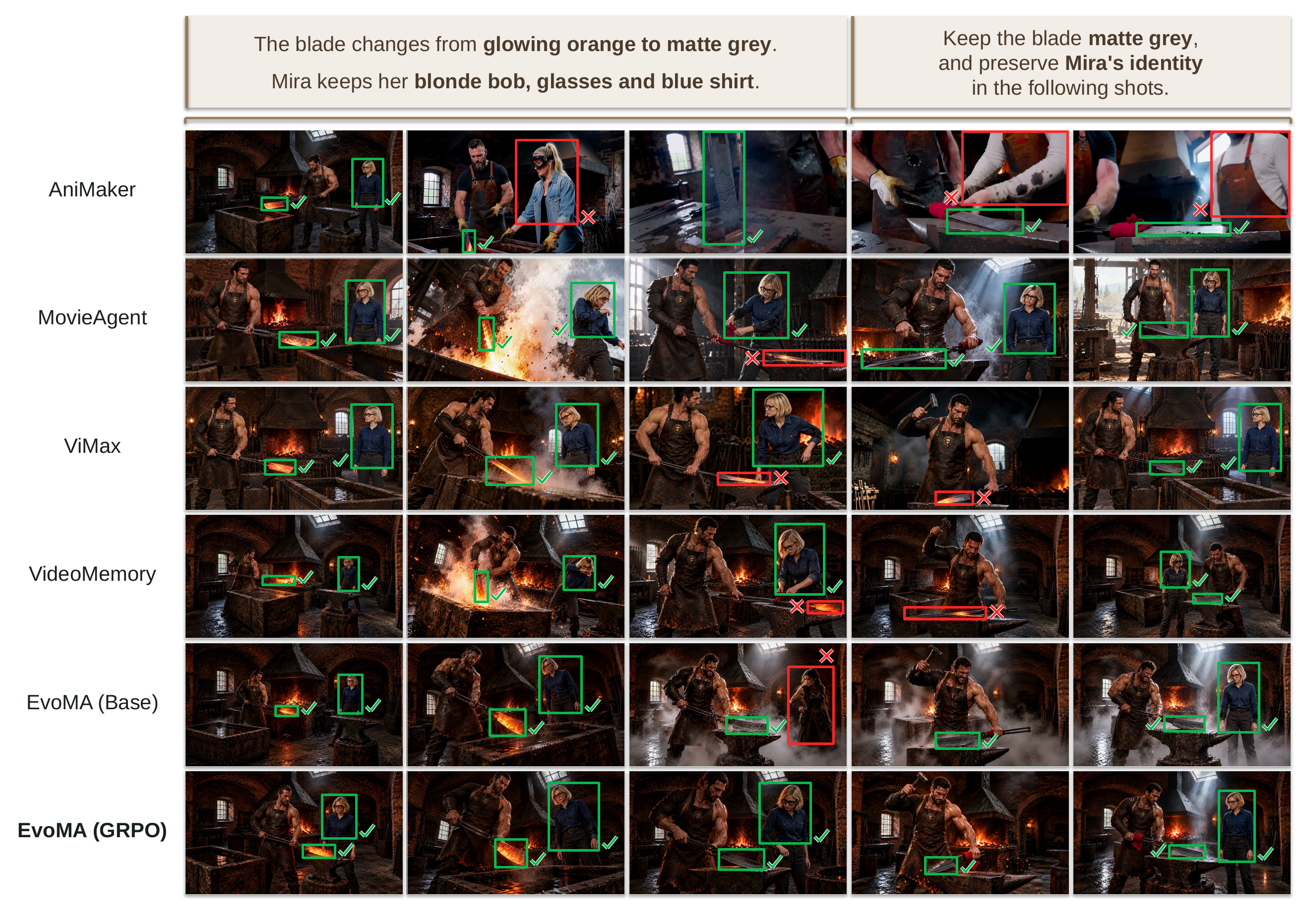}}
\caption{\textbf{Narrative state evolution on \benchlong{}.} The selected frames compare blade cooling (from glowing orange to matte grey) and Mira's identity preservation across methods. Green ($\checkmark$) and red ($\times$) denote compliance and violation of the boxed attributes.}
\label{fig:app-narrative-case007}
\end{figure}

\section{Additional Qualitative Analysis}
\label{app:additional-qualitative}

\begin{figure}[!t]\revstart
\centering
{\revstop\includegraphics[width=\textwidth]{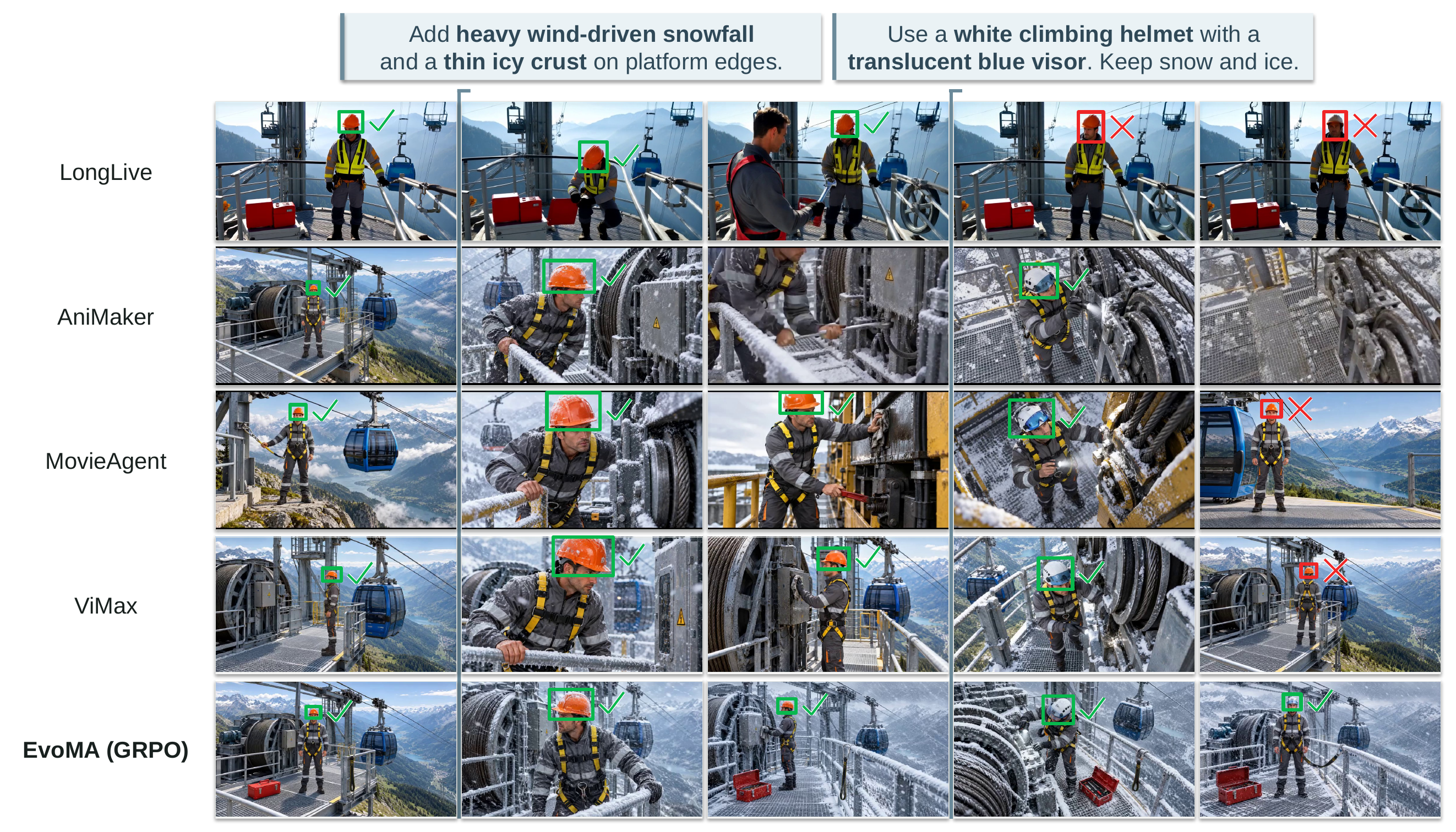}}
\caption{\textbf{Interactive state persistence on \benchinter{}.} Green ($\checkmark$) and red ($\times$) denote correct and incorrect headwear states across sequential user edits. Unobservable headwear is left unannotated.}
\label{fig:app-interactive-case002}
\end{figure}

Figures~\ref{fig:app-narrative-case007} and~\ref{fig:app-interactive-case002} provide additional qualitative comparisons on \benchlong~and \benchinter, respectively.

\paragraph{Narrative State Evolution.}
Figure~\ref{fig:app-narrative-case007} visualizes five representative shots from a blacksmith-forge narrative on \benchlong, which requires tracking an object state transition alongside persistent character identity. In this story, the forged blade begins glowing orange in the first two displayed shots, transitions to a cooled matte-grey state in the third displayed shot, and remains matte grey across the fourth and fifth displayed shots, while Mira retains her identity and appearance (blonde bob, glasses, and blue shirt) throughout. Among the baselines, AniMaker transitions the blade to matte grey but suffers from severe character identity drift, failing to preserve Mira's appearance in the second, fourth, and fifth displayed shots (and omitting her in the third). Conversely, MovieAgent, ViMax, and VideoMemory preserve Mira's identity across the shots in which she appears, but exhibit delayed state transitions on the blade: MovieAgent keeps the blade glowing orange in the third displayed shot before cooling in the fourth, whereas ViMax and VideoMemory retain the glowing orange blade across both the third and fourth displayed shots. EvoMA (Base) captures the blade's transition to matte grey from the third displayed shot onward, but loses Mira's identity in the third displayed shot. In contrast, EvoMA (GRPO) accurately commits the glowing-to-matte transition at the third displayed shot and maintains both the cooled blade state and Mira's identity across the sequence.

\paragraph{Interactive State Persistence.}
Figure~\ref{fig:app-interactive-case002} visualizes five sequential shots from a cable-car maintenance scenario on \benchinter~under two streaming user interventions. The sequence opens with a technician wearing an orange helmet under clear weather (first displayed shot). The first user edit (arriving at the second displayed shot) introduces heavy wind-driven snowfall and a thin icy crust on the platform edges while preserving the initial orange helmet across the second and third displayed shots. The second user edit (arriving at the fourth displayed shot) replaces the headwear with a white climbing helmet with a translucent blue visor while requiring the snow and ice conditions to persist across the fourth and fifth displayed shots. In Figure~\ref{fig:app-interactive-case002}, bounding boxes evaluate headwear compliance, while frames where headwear is unobservable are left unannotated. LongLive fails to realize the headwear edit at the fourth displayed shot and continues to render an orange/red helmet in the fifth displayed shot. AniMaker, MovieAgent, and ViMax realize the white climbing helmet at the onset of the second edit (fourth displayed shot), but fail to retain it in the fifth displayed shot: MovieAgent and ViMax revert to the initial orange helmet, while headwear becomes unobservable in AniMaker (as well as in its third displayed shot). Furthermore, although background weather is unannotated, EvoMA (GRPO) visibly sustains the edited snowfall and icy platform across subsequent shots while several baselines revert toward clear conditions, and faithfully preserves the white visored helmet through the end of the sequence.

\revstop

\section{System Prompts for Memory Writing, Verification, and Retrieval}
\label{app:system-prompts}

\tcbset{evomaprompt/.style={
  enhanced, breakable, listing only,
  colback=black!2, colframe=black!35,
  colbacktitle=black!7, coltitle=black,
  fonttitle=\small\bfseries,
  boxrule=0.4pt, arc=2pt,
  left=8pt, right=8pt, top=6pt, bottom=6pt,
  before skip=8pt, after skip=10pt,
  listing options={
    basicstyle=\fontencoding{T1}\fontfamily{lmtt}\fontsize{9}{10.5}\selectfont,
    columns=fullflexible, keepspaces=true,
    breaklines=true, breakatwhitespace=true,
    breakautoindent=false, breakindent=0pt,
    showstringspaces=false, tabsize=2,
    aboveskip=0pt, belowskip=0pt
  }
}}

\subsection{Writing Policy}
\label{app:writer-system-prompt}
We provide the system prompts for the memory writing policy ($\pi_\theta^{\mathrm{write}}$), grounded verifier ($\operatorname{Verify}$), and state retrieval policy ($\pi_\phi^{\mathrm{ret}}$). While state features ($\delta_{e,k}$) can also be parameterized as structured key-value dictionaries (as illustrated in Figure~\ref{fig:overview}a), all policy training and quantitative evaluations (including Base, SFT, and GRPO) instantiate Section~\ref{sec:method} with a unified prompt configuration: (1)~state features ($\delta_{e,k}$) are expressed in concise textual form so that characters, scenes, and objects share a homogeneous action space; and (2)~the policies emit structured JSON actions directly under implicit deliberation $\tau_t$, reducing online latency and aligning cleanly with value-span token credit assignment (Appendix~\ref{app:training-details}).

The writer first makes a gate decision (\textsc{noop} or \textsc{write}) for each category.
Within a category selected for writing, it proposes entity-level additions or
updates supported by the current clip, predicting the target entity
identifier, base-state index (for updates), reusable state features, and
evidence timestamps.

\tcbinputlisting{evomaprompt,
  title={Writer system prompt},
  title after break={Writer system prompt (continued)},
  listing file={sections/prompts/writer.txt}}

\subsection{Grounded Verifier}
\label{app:verifier-system-prompt}
The verifier processes one proposed write at a time, using attached
source frames and relevant memory context. Its output specifies a verdict and,
when applicable, an executable memory action.

\tcbinputlisting{evomaprompt,
  title={Verifier system prompt},
  title after break={Verifier system prompt (continued)},
  listing file={sections/prompts/verifier.txt}}

\subsection{Retrieval Policy}
\label{app:retriever-system-prompt}
The retriever selects existing entity-state references for the next clip's
first frame. For each memory category, it decides whether references are
needed and, if so, returns the entity and state indices of the selected entries.

\tcbinputlisting{evomaprompt,
  title={Retriever system prompt},
  title after break={Retriever system prompt (continued)},
  listing file={sections/prompts/retriever.txt}}

\section{Shot-Initial Frame Evaluation Prompts}
\label{app:first-frame-judge-prompts}
We provide the system prompts used for automated identity consistency ($I$) and state alignment ($S$) evaluation (Appendix~\ref{app:first-frame-evaluation}), where $T$ denotes the target entity, $A$ its identity anchor frame, and $F$ the evaluated shot-initial frame.

\tcbset{evomajudge/.style={evomaprompt}}

\subsection{Character Evaluation}
\label{app:judge-character}

\tcbinputlisting{evomajudge,
  title={Character Identity Consistency ($I$)},
  title after break={Character Identity Consistency ($I$) (continued)},
  listing file={sections/prompts/first_frame_judge/character_I.txt}}

\tcbinputlisting{evomajudge,
  title={Character State Alignment ($S$)},
  title after break={Character State Alignment ($S$) (continued)},
  listing file={sections/prompts/first_frame_judge/character_S.txt}}

\subsection{Scene Evaluation}
\label{app:judge-environment}

\tcbinputlisting{evomajudge,
  title={Scene Identity Consistency ($I$)},
  title after break={Scene Identity Consistency ($I$) (continued)},
  listing file={sections/prompts/first_frame_judge/environment_I.txt}}

\tcbinputlisting{evomajudge,
  title={Scene State Alignment ($S$)},
  lines before break=6,
  title after break={Scene State Alignment ($S$) (continued)},
  listing file={sections/prompts/first_frame_judge/environment_S.txt}}

\subsection{Object Evaluation}
\label{app:judge-noteworthy}

\tcbinputlisting{evomajudge,
  title={Object Identity Consistency ($I$)},
  title after break={Object Identity Consistency ($I$) (continued)},
  listing file={sections/prompts/first_frame_judge/noteworthy_I.txt}}

\tcbinputlisting{evomajudge,
  title={Object State Alignment ($S$)},
  title after break={Object State Alignment ($S$) (continued)},
  listing file={sections/prompts/first_frame_judge/noteworthy_S.txt}}

\end{document}